\documentclass[a4paper,11pt]{article}
\usepackage{amssymb,enumerate,amsmath,epsfig,amsthm,authblk,dsfont,bm}
\usepackage{smile}
\usepackage[margin=1in]{geometry}
\usepackage{setspace,color}
\usepackage{tikz}
\usetikzlibrary{positioning,arrows.meta,decorations.pathreplacing}
\usepackage{epstopdf}
\usepackage{grffile}
\usepackage{makecell}
\usepackage{graphbox}

\usepackage{hyperref}
\hypersetup{
	colorlinks=true,
	linkcolor=blue,
	citecolor=blue,
	filecolor=blue,      
	urlcolor=blue
}

\providecommand{\keywords}[1]{\textbf{Key words:} #1}

\newcommand{\bone}{\mathbf{1}}
\newcommand{\diver}{\mathrm{div}}
\newcommand{\real}{\mathrm{Real}}

\newtheorem{principle}{Principle}

\newcommand{\Sig}{\mathrm{Sig}}
\newcommand{\ReLU}{\mathrm{ReLU}}

\newcommand{\prox}{\mathrm{prox}}

\begin{document}
	\title{Variational Neural Networks: A Unified Framework to Turn Variational Models into Deep Neural Networks}
	\date{}
	
	\author{Xue-Cheng Tai\thanks{NORCE Norwegian Research Centre, Nyg\r{a}rdstangen, NO-5838 Bergen, Norway Email: xtai@norceresearch.no, xuechengtai@gmail.com. The work of Xue-Cheng Tai is partially supported by NORCE Kompetanseoppbygging program and RCN project SAPPHIRE 358034.}, 
		Hao Liu\thanks{Corresponding author. Department of Mathematics, Hong Kong Baptist University, Kowloon Tong, Hong Kong. Email: haoliu@hkbu.edu.hk. The work of Hao Liu is partially supported by the National Natural Scientific Foundation of China 12471276, HKRGC GRF 12301925 and 12302926, and Guangdong and Hong Kong Universities ``1+1+1'' Joint Research Collaboration Scheme 2025A0505000007.},
		Jean-Michel Morel\thanks{Division of Industrial Data Science, Lingnan University, Tuen Mun, Hong Kong. Email: jeanmichelmorel@ln.edu.hk. The work of Jean Michel Morel is partially supported by HKRGC GRF 11309925.}, 
		Raymond H. Chan\thanks{School of Data Science and Department of Operations and Risk Management, Lingnan University, Tuen Mun, Hong Kong. Email: raymond.chan@ln.edu.hk. The work of Raymond H. Chan is partially supported by the InnoHK Project at Hong Kong Centre for Cerebro-cardiovascular Health Engineering (COCHE), HKRGC Grants No. LU13300125, LU11309922, and LUBGR105824.}
	}
	\maketitle
	
	\begin{abstract}
		We propose VNNs (Variational Neural Networks), a general and principled framework for systematically converting variational models into deep neural network architectures. Starting from a variational formulation comprising a data-fidelity term, a regularization term, and a feasibility constraint, we associate it with a gradient-flow-style optimal control problem augmented with learnable linear control variables and, optionally, data-adaptive parameters in any term of the model. We then derive an operator-splitting algorithm to solve the resulting controlled gradient flow. A central theoretical contribution is the \emph{regularizer-induced activation principle}: once the controlled gradient flow is time-discretized by operator splitting, the activation function at each nonlinear substep is not a free design choice but is fully determined by the nonlinear component of the model gradient, which typically arises from the regularizer and the feasibility constraint, while the linear layers encode the linear component of the model gradient together with the learnable controls. This principle establishes an explicit and interpretable correspondence between variational models and deep neural network design, and recovers several existing interpretable networks as special instances of VNNs. The framework is general and modular: different variational models, splitting strategies, and spatial discretizations yield distinct but mathematically interpretable architectures from the same underlying continuous formulation. To demonstrate its flexibility, we instantiate VNNs for image denoising under three regularization schemes, including total variation, nonlocal total variation, and cosine-transform-based regularization, each yielding a distinct network in which the activation is itself a small, structured optimization subroutine. Systematic numerical experiments show that VNNs are competitive with, and in several cases outperform, representative state-of-the-art networks.
	\end{abstract}
	
	
	\section{Introduction}
	Deep neural networks have achieved remarkable success across a broad range of disciplines, with prominent examples in natural language processing \cite{graves2013speech}, scientific computing \cite{lu2021learning}, and computer vision \cite{krizhevsky2012imagenet}. Despite their impressive empirical performance, most of such networks are purely data-driven constructions, offering limited insight into the principles that underlie their effectiveness. In particular, architectural choices such as the number of layers, the connectivity pattern, and especially the activation function are typically made on heuristic or empirical grounds, with little theoretical guidance. Developing rigorous mathematical explanations for the mechanisms of deep neural networks, and leveraging prior information from variational models to guide network design and improve performance, have therefore emerged as central research directions in modern deep learning \cite{xu2024worth}.
	
	A line of research has explored connections between deep neural networks and continuous mathematical systems. Several works \cite{chen2018neural,ma2020machine,benning2019deep,weinan2017proposal} have interpreted deep networks as discretizations of continuous dynamical systems, providing a principled perspective on network depth and stability. In particular, Chen et al. \cite{chen2018neural} proposed Neural ODE, which formalizes the connection between residual networks and ordinary differential equations and treats the network depth as a continuous variable. Ruthotto and Haber \cite{haber2018stable,ruthotto2020deep} drew ideas on both partial and ordinary differential equations to design network architectures with improved stability guarantees, while connections between neural networks and optimal control have been further examined in \cite{benning2019deep}. On the PDE side, Long et al. \cite{long2018pde} used finite difference schemes to construct networks capable of discovering governing equations from data, and weak formulations have been integrated with adversarial training to solve PDEs and optimal design problems \cite{zang2020weak,bao2026weak}. In the direction of multiscale methods, He and Xu proposed MgNet \cite{he2019mgnet}, a multigrid-inspired architecture that processes information across multiple scales; the structural affinity between encoder--decoder networks and multiscale analysis has been similarly observed in \cite{haber2018learning}, and a continuous UNet grounded in a second-order ODE was subsequently proposed in \cite{cheng2023continuous}.
	
	A complementary body of work has focused on embedding classical iterative algorithms directly into network design. Yang et al. proposed ADMM-CSNet \cite{yang2018admm} by unrolling an ADMM algorithm for compressed sensing, demonstrating that algorithm unrolling can produce interpretable and high-performing architectures. Plug-and-play methods \cite{venkatakrishnan2013plug} take a related but distinct approach, replacing the proximal operator in an iterative scheme with a learned denoiser to serve as a universal deep prior; this paradigm has been successfully applied to a range of image processing problems \cite{zhang2021plug,martin2024pnp}. Inspired by the structural analogy between neural networks and operator-splitting methods, Lan et al. proposed DOSnet \cite{lan2023dosnet} to solve PDEs. DOSnet was later incorporated with physical
	constraints in \cite{huang2026pi}, giving rise to PI-DOSnet.
	Image regularization priors have also been used to derive regularizing operations that are appended to network architectures and constrain output to possess desired structural properties \cite{liu2022deep,li2026topology,zhang2025deep}. In \cite{luo2025neurtv}, neural networks are used to represent images, on which one can directly apply variational regularizers such as total variation. Finally, by introducing a stochastic gradient kernel, it was shown in \cite{guo2026interpolation} that the expected output of a network admits a path-kernel representation, establishing a bridge between network behavior and generalization error analysis.

	Most directly related to the present work is a recent line of research that seeks rigorous mathematical foundations for encoder--decoder architectures. Tai et al. \cite{tai2024pottsmgnet,tai2024mathematical} proposed PottsMGNet, a framework for image segmentation that establishes a precise equivalence between a large class of encoder--decoder networks, including UNet, and an operator-splitting algorithm for a Potts-model-based optimal control problem. The framework synthesizes the Potts model, operator-splitting methods, and multigrid techniques into a unified theoretical account of network structure, identifying the algorithmic roles of individual architectural components. This framework was subsequently extended in \cite{tai2025mathematical} to provide a mathematical interpretation of transformers, showing that they can also be understood as operator-splitting algorithms, in this case applied to a structured integro-differential equation. A related variant, Double-well Net \cite{liu2024double}, connects networks with the MBO (Merriman--Bence--Osher) scheme, itself an instance of operator splitting, to solve the Potts model for image segmentation. In this approach, the region force term in the Potts model is parameterized by a UNet, providing a principled and data-driven mechanism for learning problem-specific features within a mathematically grounded framework. Although these works convincingly demonstrate the value of variational and operator-splitting perspectives, each is tied to a specific variational model. So far, a general recipe for turning an \emph{arbitrary} variational model into a deep neural network architecture has been missing.
	
	In this paper, we propose VNNs (Variational Neural Networks), a general framework that fills this gap by systematically converting any variational model into a deep neural network architecture. Let $f$ denote the data to be processed. Starting from a general variational model
	\begin{equation}
		\min_{v\in \Sigma} F(v) + R(v),
		\label{eq:general_variational_model_intro}
	\end{equation}
	comprising a data-fidelity term $F(v)$, a regularization term $R(v)$ encoding prior knowledge, and a feasibility constraint $\Sigma$, we associate this variational problem with a gradient-flow-style optimal control problem driven by the subdifferential $\partial_v E$ of the energy $E=F+R+I_{\Sigma}$, augmented with learnable linear control variables and, optionally, data-adaptive parameters within the model itself. The framework augments the gradient flow in three increasingly general ways: (i) by introducing learnable linear control variables $W(t)$ and $d(t)$ that steer the evolution of the system within a finite time horizon (VNN--I); (ii) by allowing data-adaptive parameters in any term in the variational model parameterized by a small subnetwork (VNN--II); and (iii) by combining both (VNN--III). We then derive an operator-splitting algorithm to solve the resulting controlled gradient flow. The specific choice of splitting and spatial discretization is itself a modeling decision: different choices yield different but mathematically interpretable network architectures. As a concrete example, in our image-denoising experiments, we adopt a hybrid operator-splitting scheme \cite{tai2024pottsmgnet} on a multigrid V-cycle \cite{tai2002global,xu1992iterative}, which produces an encoder--decoder architecture with skip connections.

	A central theoretical observation, which we formalize as the \emph{regularizer-induced activation principle}, is that once the controlled gradient flow is time-discretized by operator splitting, the activation function at each nonlinear substep is \emph{not a free design choice}, but is fully determined by the pair $(R,\Sigma)$: it is exactly the resolvent (proximal operator) of the regularizer and feasibility constraint. Linear layers, in turn, encode the linear component of the model gradient and the learnable control variables. This principle subsumes a wide range of activations under a single variational origin: a non-negativity constraint induces ReLU; a box constraint induces clipped ReLU; an entropy regularizer induces a regularized sigmoid; a double-well potential induces a cubic resolvent; and an $\ell_1$ regularizer in a transform domain induces soft-thresholding. As a result, several existing interpretable networks---including CNNs/UNets, PottsMGNet, and Double-well Net---are recovered as specific instances of VNNs, with their activations derived rather than postulated. Our framework also clearly distinguishes itself from algorithm unrolling, which can be viewed as the special case of VNNs with no controls and a fixed regularizer, and from plug-and-play methods, which replace the resolvent by a black-box denoiser whereas VNNs realize it as an explicit, interpretable activation.
	
	Our main contributions are summarized as follows:
	\begin{enumerate}
		\item We propose VNNs, a systematic and principled framework for converting variational models into deep neural network architectures via an operator-splitting algorithm derived from a gradient-flow-style optimal control formulation. The framework supports three increasingly general levels of learnable structure (VNN--I/II/III), allowing learnable linear control variables and data-adaptive parameters in any term of the variational model.
		\item We establish the regularizer-induced activation principle, which shows that the activation function at each nonlinear substep is fully determined by the regularizer and feasibility constraint of the underlying variational model, rather than being chosen heuristically. The principle unifies a range of existing interpretable networks as special instances of VNNs, and clarifies the relationship of the framework to algorithm unrolling and plug-and-play methods.
		\item The framework is general and modular: different variational models, splitting strategies, and spatial discretizations yield distinct but mathematically interpretable network architectures from the same underlying continuous formulation.
		\item We instantiate the framework for image denoising with three concrete regularizers, including total variation (VNN--TV), nonlocal total variation (VNN--NLTV), and cosine-transform-based regularization (VNN--CT), using a hybrid operator-splitting scheme on a multigrid V-cycle. Each instance produces a distinct, mathematically interpretable architecture in which the activation is itself a small, structured optimization subroutine.
		
	\end{enumerate}
	
	The remainder of this paper is organized as follows. In Section~\ref{sec:framework}, we develop the VNNs framework, reformulating a general variational model as a controlled gradient flow, deriving its operator-splitting realization and stating the regularizer-induced activation principle. Section~\ref{sec.library} builds a library of regularizer-induced activations corresponding to a range of regularizers and constraints, including the new VNN--TV, VNN--NLTV, and VNN--CT instances. Section~\ref{sec.unification} shows that several existing interpretable networks are recovered as  VNNs instances. The numerical discretization and implementation details are described in Sections~\ref{sec.discretization} and~\ref{sec.implementation}, respectively. Systematic numerical experiments on image denoising, including comparisons against state-of-the-art networks, are reported in Section~\ref{sec.experiment}. Section~\ref{sec.conclusion} concludes the paper.
	
	\section{The VNNs framework}
	\label{sec:framework}
	\subsection{From variational models to controlled gradient flow}
	The VNNs framework systematically converts a variational model into a deep neural network. A general variational model seeks a minimizer $u$ for an energy functional $E(v)$:
	\begin{equation}
		\min_{v\in \Sigma} F(v) + R(v),
		\label{eq:general_variational_model}
	\end{equation}
	where $F(v)$ is a data fidelity term, $R(v)$ is a regularization term that encodes prior knowledge, and $\Sigma$ is a constraint of $v$. 
	Defining the indicator function of the set $\Sigma$ as
	$$
	I_{\Sigma}(v)=\begin{cases}
		0 & \mbox{ if } v\in \Sigma,\\
		+\infty & \mbox{ if } v\notin \Sigma,
	\end{cases}
	$$
	we convert (\ref{eq:general_variational_model}) into an unconstrained problem
	\begin{equation}
		\min_{v} E(v) = F(v) + R(v)+ I_{\Sigma}(v).
		\label{eq:unconstrained_model}
	\end{equation}
	
	The minimizer $u$ is a stationary point of the energy that satisfies the Euler-Lagrange equation $\partial E(u) = \partial F(u) + \partial R(u) + 
	\partial I_\Sigma (u)  \ni 0$.
	To find the stationary point, one follows the associated gradient flow
	\begin{align}
		&\frac{\partial u}{\partial t} \in \nonumber\\
		&- \partial_v E(u) = - \left( \partial_v F(u) + \partial_v R(u) + \partial_v I_\Sigma (u) \right), \nonumber \\
		&u(0) = u_0,    \label{eq:gradient_flow}
	\end{align}
	where $t$ is an artificial time variable. The solution $u$ is the steady-state solution of this gradient flow, i.e., as $t \to \infty$.
	
	The VNNs framework extends the gradient flow in \eqref{eq:gradient_flow} in three increasingly general ways, each adding an additional learnable structure.

	\subsubsection*{(I) Linear control variables}
	The first approach is to introduce linear control variables into the gradient flow equation. This modification allows us to steer the evolution of the system towards a more desirable solution within a finite time horizon, rather than waiting for it to reach a steady state. Specifically, we augment the gradient flow equation \eqref{eq:gradient_flow} with learnable, time-dependent linear operators. This results in the following optimal control problem:
	\begin{equation}
		\frac{\partial u}{\partial t} + \partial_v E(u) + W(t)  u + d(t) \ni  0, \quad u(0) = u_0,
		\label{eq:controlled_gradient_flow}
	\end{equation}
	where $W(t)$ is a time-dependent linear operator and $d(t)$ is a time-dependent bias term. These are the control variables that will be learned from the data. The initial condition $u_0$ is typically a function of the input data $f$, i.e., $u_0 = H(f)$.
	The goal is to find  optimal controls $\{W(t), d(t)\}$ over a finite time interval $[0, T]$ such that the final state $u(T)$ is close to a desired ground truth. 
	\emph{This formulation differs from algorithm unrolling}: unrolling discretizes a fixed iterative algorithm and learns only its hyperparameters, while \eqref{eq:controlled_gradient_flow} introduces genuine new degrees of freedom on top of the variational gradient flow.
	
	\subsubsection*{(II) Data-adaptive regularizer parameters}
	The second approach is to learn data-dependent quantities within the variational model itself. Many variational models include quantities (such as parameters or functions) that are typically hand-crafted, such as spatial weights, transform-domain weights, or nonlocal affinities. In VNNs, we can parameterize these quantities as learnable functions of the input data.
	
	Let the energy functional depend on a set of quantities, collected in $Q(f)$, which may be constants or functions of the input data $f$:
	\begin{equation}
		E(u; f, Q(f)).
	\end{equation}
	We parameterize $Q(f)$ using a learnable mapping $\Pi_\theta$, such as a small neural network, with its own trainable weights $\theta$:
	\[
	Q(f) = \Pi_\theta(f).
	\]
	The gradient flow equation then becomes:
	\begin{equation}
		\frac{\partial u}{\partial t} + \partial_v E(u; f, \Pi_\theta(f)) \ni 0, \quad u(0) = u_0.
		\label{eq:adaptive_gradient_flow}
	\end{equation}
	In this formulation, the evolution of $u$ is governed by a data-adaptive energy landscape. The parameters $\theta$ are learned end-to-end by minimizing a loss function on the training data. This approach allows the model to learn optimal, problem-specific priors directly from examples within the framework of variational models.
	
	\subsubsection*{(III) Full VNNs}
	
	The most general and powerful version of the VNNs framework combines both approaches. We introduce linear control variables into the data-adaptive gradient flow, yielding the following comprehensive optimal control problem:
	\begin{align}
		&\frac{\partial u}{\partial t} + \partial_v E(u; f, \Pi_\theta(f)) + W(t)  u + d(t) \ni 0,\nonumber\\ 
		&u(0) = u_0.
		\label{eq:full_controlled_flow}
	\end{align}
	Here, the set of all learnable parameters $\Theta$ includes the linear controls $\{W(t), d(t)\}$ and the prior-learning parameters $\theta$.
	
	\subsection{The control problem}
	Equations  (\ref{eq:controlled_gradient_flow}), (\ref{eq:adaptive_gradient_flow}) and (\ref{eq:full_controlled_flow}) can be formulated as a learning problem where we minimize a loss function over a dataset. Let $\Theta$ denote all learnable parameters (controls and prior parameters), and $\mathcal{N}(\Theta;f)$ be the solution map $f\mapsto u(T)$. Given a training dataset $\{(f_i, v_i)\}_{i=1}^{N_f}$, where $v_i$ is the desired output for input $f_i$, we learn the optimal controls by solving
	\begin{align}
		\min_{\Theta} \frac{1}{N_f} \sum_{i=1}^{N_f} \mathcal{L}(\mathcal{N}(\Theta; f_i), v_i),
	\end{align}
	where $\mathcal{L}$ is a suitable loss function. 
	For each variational model, constructing a numerical approximation of the solution operator $\mathcal{N}$, in both time and space, that produces an efficient deep neural network is a nontrivial technical task.
	
	Before solving this problem numerically, the natural question is whether there exists a set $\Theta$ of network parameters  such that $\mathcal{N}(\Theta;f_i)$ is close to $v_i$ for all $i$. The answer is affirmative: \cite{chen2026neuralflowoperatorsapproximate} proves an approximate controllability result for this class of control problems. In the language of deep neural network approximation theory, this corresponds to a universal approximation property.
	
	\subsection{From controlled gradient flow to a neural network: a prototype construction}
	\label{sec.control}
	Operator splitting methods are well-established techniques for solving large and complex scientific problems; see, e.g., \cite{glowinski2017some}. In the context of deep learning, several recent works have shown that deep neural networks can be regarded as operator-splitting algorithms applied to suitable operators; see, e.g., PottsMGNet \cite{tai2024pottsmgnet}, the mathematical explanation of UNet \cite{tai2024mathematical}, and the mathematical explanation of Transformers \cite{tai2025mathematical}. In what follows, we use operator-splitting methods to discretize \eqref{eq:full_controlled_flow} and construct a corresponding deep neural network.
	
	In \cite{tai2024pottsmgnet,tai2024mathematical}, it was shown that the encoder--decoder layers in DNNs amount to a multigrid discretization of the control variables $W$ and $d$. For simplicity of presentation, let us first discretize the operator $W(t)u + d(t)$ on a single grid. We will show in the appendix that the encoder--decoder structure of DNNs is, in fact, a multigrid discretization of this operator, combined with a suitable operator-splitting discretization of \eqref{eq:full_controlled_flow}.
	
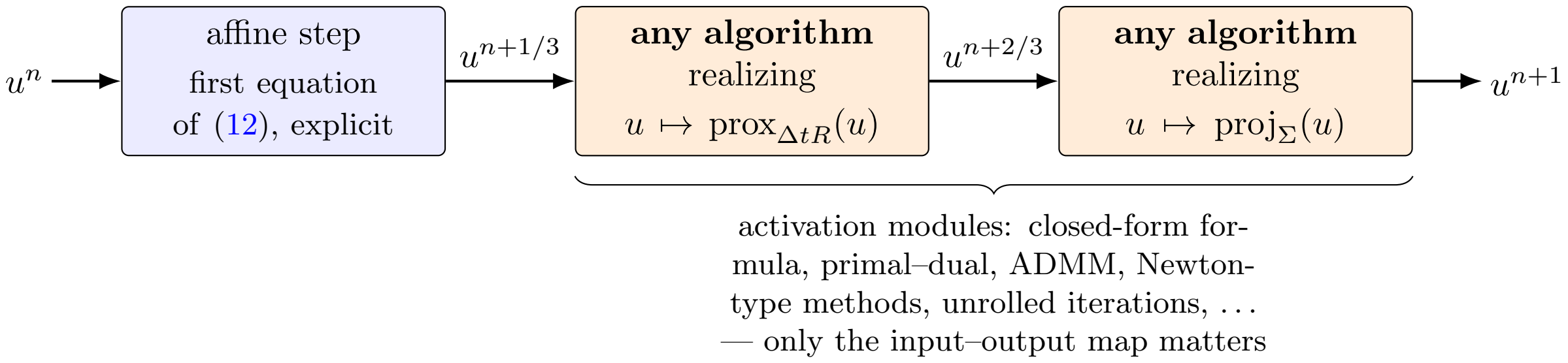
\begin{figure*}[t!]
		\centering
		\resizebox{\textwidth}{!}{%
			\begin{tikzpicture}[
				node distance=5mm and 7mm,
				var/.style={inner sep=2pt, font=\small},
				affbox/.style={draw, rounded corners=2pt, fill=blue!8, minimum height=15mm, text width=30mm, align=center, font=\small},
				algbox/.style={draw, rounded corners=2pt, fill=orange!15, minimum height=15mm, text width=33mm, align=center, font=\small},
				arr/.style={-{Latex[length=2.2mm]}, thick}
				]
				\node[var] (un) {$u^{n}$};
				\node[affbox, right=of un] (aff) {affine step\\[2pt] {\footnotesize first equation of \eqref{eq.hybrid.solver}, explicit}};
				\node[algbox, right=13mm of aff] (prox) {\textbf{any algorithm}\\ realizing\\[2pt] $u\mapsto\prox_{\Delta t R}(u)$};
				\node[algbox, right=13mm of prox] (proj) {\textbf{any algorithm}\\ realizing\\[2pt] $u\mapsto\mathrm{proj}_\Sigma(u)$};
				\node[var, right=of proj] (unp) {$u^{n+1}$};
				\draw[arr] (un) -- (aff);
				\draw[arr] (aff) -- node[above, font=\small] {$u^{n+1/3}$} (prox);
				\draw[arr] (prox) -- node[above, font=\small] {$u^{n+2/3}$} (proj);
				\draw[arr] (proj) -- (unp);
				\draw[decorate,decoration={brace,mirror,amplitude=5pt}]
				([yshift=-2mm]prox.south west) -- ([yshift=-2mm]proj.south east)
				node[midway, below=7pt, text width=72mm, align=center, font=\footnotesize]
				{activation modules: closed-form formula, primal--dual, ADMM, Newton-type methods, unrolled iterations, \dots\ --- only the input--output map matters};
		\end{tikzpicture}}%
		
		\caption{One time step of scheme \eqref{eq.hybrid.solver} as a sequence of network modules. The two implicit substeps (the proximal step for $R$ and the projection onto $\Sigma$) are defined solely by their input--output maps, so any algorithm that takes the output of the preceding substep as input and returns the solution of the corresponding implicit equation can be plugged in, without changing the network architecture.}
		\label{fig.blackbox.modules}
	\end{figure*}

	Assume that the variational model has the form \eqref{eq:unconstrained_model}, so that the controlled gradient flow \eqref{eq:full_controlled_flow} is driven by the operator $W(t)\,u+d(t)+\partial_v F(u)+\partial_v R(u)+ \partial_v I_\Sigma(u)$. We use the hybrid operator-splitting method of \cite[Appendix D]{tai2024pottsmgnet}, which extends the Lie scheme of \cite[Section 2.2]{glowinski2017some}, to discretize \eqref{eq:full_controlled_flow} with the following three-operator splitting:
	\begin{align}
		&A_1(u)=W(t)\,u+d(t) + \partial_v F(u),\nonumber\\
		& A_2(u)=\partial_v R(u),\quad A_3(u)=\partial_v I_\Sigma(u).
		\label{eq.split.ops}
	\end{align}
	We uniformly discretize the time interval $[0,T]$ into $N_t+1$ grid points with step size $\Delta t=T/N_t$, and write $t^n=n\Delta t$ and $u^n=u(t^n)$. The hybrid Lie scheme advances $u^n$ to $u^{n+1}$ through three fractional steps, treating $A_1$ explicitly and the remaining operators implicitly:
	\begin{equation}
		\begin{cases}
			\dfrac{u^{n+1/3}-u^{n}}{\Delta t}+A_1(u^{n})=0,\\[6pt]
			\dfrac{u^{n+2/3}-u^{n+1/3}}{\Delta t}+A_2(u^{n+2/3})\ni 0,\\[6pt]
			\dfrac{u^{n+1}-u^{n+2/3}}{\Delta t}+A_3(u^{n+1})\ni 0.
		\end{cases}
		\label{eq.hybrid.split}
	\end{equation}
	By solving each substep, the scheme can be written equivalently in resolvent form
	\begin{equation}
		\begin{cases}
			u^{n+1/3}=\\
			\bigl(I_{\rm id}-\Delta t\,W(t^n)\bigr)\,u^{n}-\Delta t\,d(t^n)-\Delta t\,\partial_v F(u^{n}),\\[4pt]
			u^{n+2/3}=\\
			\bigl(I_{\rm id}+\Delta t\,\partial_v R\bigr)^{-1}\bigl(u^{n+1/3}\bigr)=\prox_{\Delta t R}\bigl(u^{n+1/3}\bigr),\\[4pt]
			u^{n+1}=\bigl(I_{\rm id}+ \partial_v I_\Sigma\bigr)^{-1}\bigl(u^{n+2/3}\bigr)=\mathrm{proj}_\Sigma\bigl(u^{n+2/3}\bigr),
		\end{cases}
		\label{eq.hybrid.solver}
	\end{equation}
	where $I_{\rm id}$ denotes the identity operator. Some remarks about this newly created DNN are given below:
	\begin{itemize}
		\item \textbf{One time step is a network layer.} Scheme \eqref{eq.hybrid.solver} has the structure of a single network layer: the explicit first step is an affine update, and the two implicit steps are its nonlinear activation. Advancing $u^n\to u^{n+1}$ therefore corresponds to one network layer, and solving \eqref{eq:full_controlled_flow} over $[0,T]$ yields a network with $N_t$ layers.
		
		\item \textbf{The activation is determined by the model.} The affine step carries the control $(W,d)$ and the fidelity gradient $\partial_v F$ (affine in $u$ when $F$ is quadratic), while the activation is the pair of resolvents $\prox_{\Delta t R}$ and $\mathrm{proj}_\Sigma$ of the regularizer $R$ and the constraint $I_\Sigma$. The activation is thus fully determined by the variational model rather than chosen by hand, as formalized in the regularizer-induced activation principle below. Every component then has an explicit variational meaning, so the network is interpretable by design and inherits the guarantees of the model, such as feasibility through $\mathrm{proj}_\Sigma$.
		
		\item \textbf{Recovering the encoder--decoder structure.} The first equation of \eqref{eq.hybrid.solver} discretizes $A_1$ explicitly on a single grid. Discretizing it instead on a multigrid hierarchy, with the step approximated by a hybrid operator-splitting scheme, recovers the encoder--decoder architecture of commonly used DNNs. This structure is not imposed but arises naturally from the multigrid discretization of the linear control operator $W(t)u+d(t)$, so the resulting network remains mathematically interpretable; see Section~\ref{sec.implementation} and Appendix~\ref{app.decomposition}, as well as \cite[Appendix D]{tai2024pottsmgnet}, for details.
		
		\item \textbf{The splitting is not unique.}
		The three-operator splitting \eqref{eq.split.ops} is only one choice. Several operators may be merged into a single substep, treating some implicitly and the others explicitly---for instance, separating $\partial_v F$ from $A_1$ and treating it as its own implicit substep---or, conversely, $F$ or $R$ may be split into several suboperators, as dictated by the model and the solver. Each choice yields a different but equally interpretable architecture from the same continuous problem~\eqref{eq:full_controlled_flow}.
		
		\item \textbf{Explicit or implicit affine step.}
		The explicit first substep is inexpensive, but stability restricts the step size, whereas the implicit substeps, being resolvent evaluations, are unconditionally stable. Therefore, one may  subcycle the explicit step with a smaller step size before applying the two implicit steps once: setting $w^{0}=u^{n}$,
		\begin{equation}
			\frac{w^{j+1}-w^{j}}{\Delta t/m}+A_1(w^{j})=0,\qquad j=0,\dots,m-1,
			\label{eq.explicit.subcycle}
		\end{equation}
		and taking $u^{n+1/3}=w^{m}$, which stacks several affine layers before each pair of activation layers. Alternatively, the affine step itself can be made implicit, replacing the first equation of \eqref{eq.hybrid.split} by
		\begin{align}
			&\frac{u^{n+1/3}-u^{n}}{\Delta t}+A_1(u^{n+1/3})=0,\nonumber\\
			&\text{i.e.}\qquad
			u^{n+1/3}=\bigl(I_{\rm id}+\Delta t\,A_1\bigr)^{-1}(u^{n}).
			\label{eq.affine.implicit}
		\end{align}
		For quadratic $F$, writing $\partial_v F(u)=\Lambda u+c$ with $\Lambda$ linear reduces this to the linear system
		\begin{equation*}
			\bigl(I_{\rm id}+\Delta t\,W(t^n)+\Delta t\,\Lambda\bigr)\,u^{n+1/3}
			=u^{n}-\Delta t\,\bigl(d(t^n)+c\bigr),
		\end{equation*}
		removing the restriction on $\Delta t$ at the price of one linear solve per substep, often available in closed form.
		
		\item \textbf{Implicit steps as activation modules.}
		The two implicit substeps of \eqref{eq.hybrid.solver} are specified only through their input--output maps $\prox_{\Delta t R}$ and $\mathrm{proj}_\Sigma$. Any algorithm that returns the solution of the corresponding implicit equation may be used: a closed-form formula, an iterative solver such as primal--dual, operator splitting, ADMM, or Newton-type methods, or a fixed number of unrolled iterations. Each substep is thus an activation module whose internal algorithm leaves the overall architecture unchanged; see Figure~\ref{fig.blackbox.modules}.
		
	\end{itemize}

	\subsection{A general operator-splitting construction of network layers}
	\label{sec.general.split}
	The prototype construction of Section~\ref{sec.control} relied on the separable structure $E=F+R+I_\Sigma$ and a fixed three-step split \eqref{eq.split.ops}, assigning the control together with the fidelity, the regularizer, and the constraint each to its own substep, so that one time step becomes exactly one layer. For the general data-adaptive model \eqref{eq:full_controlled_flow} this is too rigid: the gradient $\partial_v E$ need not separate so cleanly, 
	the regularizer is often itself a sum of terms whose joint resolvent is intractable,
	and it is often advantageous to spread one time step to several layers. We therefore present a general splitting strategy that distributes the operators of \eqref{eq:full_controlled_flow} across an arbitrary number $M$ of substeps. We will show that the resulting numerical scheme is again structurally equivalent to a deep neural network whose activation functions are determined by the variational model itself.
	
	We begin by decomposing the model gradient $\partial_v E(u; f, \Pi_\theta(f))$ in \eqref{eq:full_controlled_flow} into three components according to its dependence on $u$:
	\begin{align}
		&\partial_v E(u; f, \Pi_\theta(f))
		=\nonumber \\
		&\hspace{0.5cm}G_{\rm nln}(u; f, \Pi_\theta(f))
		+ G_{\rm ln}(f, \Pi_\theta(f))\,u\nonumber\\
		&\hspace{0.5cm}+ G_{\rm const}(f, \Pi_\theta(f)),
		\label{eq.decom.partialE}
	\end{align}
	where $G_{\rm nln}(u; f, \Pi_\theta(f))$ collects the terms that are nonlinear in $u$, $G_{\rm ln}(f, \Pi_\theta(f))$ is a linear operator acting on $u$, and $G_{\rm const}(f, \Pi_\theta(f))$ is independent of $u$. This split is dictated by how each type of term will be discretized: the linear and constant parts can be advanced by an explicit affine update, exactly like the control $W(\xb,t)\,u+d(t)$, whereas the nonlinear part must be treated implicitly through a resolvent step, which is precisely what will play the role of the activation function.
	
	We then merge the linear and constant components of $\partial_v E$ with the linear control $W(\xb,t)$ and the bias $d(t)$, and split each of the resulting operators into $M$ summands:
	\begin{align}
		W(\xb,t)+G_{\rm ln}(f, \Pi_\theta(f)) &=\sum_{k=1}^M A_k(\xb,t;f,\Pi_{\theta}(f)),\label{eq.decom.1}\\
		d(t)+G_{\rm const}(f, \Pi_\theta(f)) &=\sum_{k=1}^M b_k(\xb,t;f,\Pi_{\theta}(f)),\label{eq.decom.2}\\
		G_{\rm nln}(u;f, \Pi_\theta(f)) &=\sum_{k=1}^M S_k(u;f, \Pi_\theta(f)).
		\label{eq.decom.3}
	\end{align}
	Here the index $k$ groups one linear operator $A_k$, one bias $b_k$, and one nonlinear summand $S_k$ into a single block.
	
	The purpose of \eqref{eq.decom.1}--\eqref{eq.decom.3} is to expose the elementary operators that make up one step of the flow and then regroup them freely into blocks. The learnable control $(W,d)$ and the linear and constant parts of the model gradient are pooled together in \eqref{eq.decom.1}--\eqref{eq.decom.2}, because all of them act affinely on $u$ and can therefore be advanced by a single explicit affine update; the genuinely nonlinear part of the gradient is collected in \eqref{eq.decom.3} and will be treated implicitly. Splitting each of these three quantities into $M$ summands is the mechanism that lets us choose how many layers make up one time step: the $k$-th block $(A_k,b_k,S_k)$ becomes the $k$-th layer, so one step of the flow is realized by $M$ stacked layers rather than by the single triple used in Section~\ref{sec.control}. The number $M$ and the way the operators are distributed are modeling choices. They allow us, for instance, to place each term of a composite regularizer $R=\sum_k R_k$ in its own block so that every layer need realize only one simple activation instead of the proximal map of a complicated sum, to interleave explicit and implicit substeps as in the subcycling scheme \eqref{eq.explicit.subcycle}, and to build deeper per-step networks when this improves expressivity. The prototype construction of Section~\ref{sec.control} is recovered as the special case in which the nonlinear part is assigned to two blocks, $S_1=\partial_v R$ and $S_2=\partial_v I_\Sigma$, while the fidelity gradient is carried by the affine blocks.
	
	Based on the decomposition \eqref{eq.decom.1}--\eqref{eq.decom.3}, we apply a hybrid Lie splitting scheme to advance from $u^n$ to $u^{n+1}$ in $M$ substeps. We uniformly discretize the time interval $[0,T]$ into $N_t+1$ grid points with step size $\Delta t=T/N_t$, and write $t^n=n\Delta t$ and $u^n=u(t^n)$. For $k=1,\dots,M$, we compute
	\begin{align}
		\begin{cases}
			\dfrac{\widetilde{u}^{n+k/M}-u^{n+(k-1)/M}}{\Delta t}\\
			\hspace{0.5cm}+A_k(\xb,t^n;f,\Pi_{\theta}(f))\,u^{n+(k-1)/M}\\
			\hspace{0.5cm}+b_k(\xb,t^n;f,\Pi_{\theta}(f))=0,\\[6pt]
			\dfrac{u^{n+k/M}-\widetilde{u}^{n+k/M}}{\Delta t}+S_k(u^{n+k/M};f,\Pi_{\theta}(f))\ni 0.
		\end{cases}
		\label{eq.block}
	\end{align}
	The first equation is a linear, explicit update producing $\widetilde{u}^{n+k/M}$, while the second is an implicit nonlinear update producing $u^{n+k/M}$. Equivalently, \eqref{eq.block} can be written as
	\begin{align}
		\begin{cases}
			\widetilde{u}^{n+k/M}=\\
			\hspace{0.5cm}\bigl(I_{\rm id}-\Delta t\,A_k(\xb,t^n;f,\Pi_{\theta}(f))\bigr)\,u^{n+(k-1)/M}\\
			\hspace{0.5cm}-\Delta t\,b_k(\xb,t^n;f,\Pi_{\theta}(f)),\\[4pt]
			u^{n+k/M}=\\
			\hspace{0.5cm}\bigl(I_{\rm id}+\Delta t\,S_k(\,\cdot\,;f,\Pi_{\theta}(f))\bigr)^{-1}\bigl(\widetilde{u}^{n+k/M}\bigr),
		\end{cases}
		\label{eq.block.solver}
	\end{align}
	where $I_{\rm id}$ denotes the identity operator and $(I_{\rm id}+\Delta t\,S_k)^{-1}$ is the resolvent of $\Delta t\,S_k$.
	
	We treat the linear operator $A_k$ explicitly in \eqref{eq.block}, which keeps the affine substep a single matrix--vector product but imposes a stability restriction on the step size $\Delta t$. When a suitable and efficient solver is available for the linear operator, the affine substep may instead be discretized implicitly,
	\begin{align}
		&\widetilde{u}^{n+k/M}= \nonumber\\
		&\bigl(I_{\rm id}+\Delta t\,A_k(\xb,t^n;f,\Pi_{\theta}(f))\bigr)^{-1} \nonumber\\
		&\cdot\bigl(u^{n+(k-1)/M}-\Delta t\,b_k(\xb,t^n;f,\Pi_{\theta}(f))\bigr),
		\label{eq.block.affine.implicit}
	\end{align}
	which removes the stability restriction at the price of solving one linear system per substep. This is attractive whenever $A_k$ admits a fast inverse, for example a closed-form formula, a diagonalization in the Fourier or DCT domain, or an efficient multigrid or fast Poisson solver. In network terms the implicit affine substep is again a linear layer, so the overall architecture is unchanged; only the way its weights are applied differs.
	
	Scheme \eqref{eq.block.solver} has exactly the structure of a single layer in a deep neural network: an affine transformation followed by a nonlinear map. The affine part encodes the linear component of the model gradient together with the learnable controls $W$ and $d$, while the nonlinear part is the resolvent $(I_{\rm id}+\Delta t\,S_k)^{-1}$, which plays the role of an activation function and is fully determined by the nonlinear component $S_k$ of the model gradient. Consequently, advancing the solution from $u^n$ to $u^{n+1}$ corresponds to $M$ network layers, and solving \eqref{eq:full_controlled_flow} over the full interval $[0,T]$ corresponds to a network with $M N_t$ layers. In this network, all network weights are control variables or model parameterization parameters, and all activation functions are derived from the variational model rather than chosen heuristically.
	
	The hybrid Lie splitting used above is only one possible choice; other splitting schemes and time discretizations yield different but equally interpretable network architectures from the same continuous problem~\eqref{eq:full_controlled_flow}.

	\subsection{The regularizer-induced activation principle}
	\label{sec.principle}
	The construction of Sections~\ref{sec.control}--\ref{sec.general.split} reveals a structural fact that we single out here, because it is the conceptual core of the VNNs framework: once the controlled gradient flow \eqref{eq:full_controlled_flow} is time-discretized by operator splitting, the activation function of every resulting layer is not a free design choice but is fully determined by the variational model. Concretely, each layer \eqref{eq.block.solver} consists of an affine map followed by the resolvent $(I_{\rm id}+\Delta t\,S_k)^{-1}$, and this resolvent \emph{is} the activation. Since the affine map absorbs the linear component of the model gradient, the control $W$, and the bias $d$, while $S_k$ is drawn from the nonlinear part of the gradient, the activation is mainly dictated by the regularizer $R$ and the feasibility constraint $\Sigma$.
	
	This is most transparent in the common case of a quadratic fidelity $F(v)$, for which $\partial_v F(v)$ is linear in $v$. The entire affine part of the layer is then linear, and every nonlinearity of the network originates from the pair $(R,\Sigma)$: different choices of $(R,\Sigma)$ generate different activations while leaving the linear layer structure unchanged. We record this as the following principle.
	\begin{principle}[Regularizer-induced activation principle]\label{prin:activation}
		Let $ S\subseteq \partial_v R + \partial_v I_\Sigma$ be the nonlinear piece assigned to a substep of the operator splitting of (\ref{eq:full_controlled_flow}). Then that substep is a network layer of the form (\ref{eq.block.solver}), in which:
		\begin{enumerate}
			\item the linear part encodes the fidelity term, the control $W$, and the bias $d$;
			\item the activation function is exactly the resolvent
			\begin{equation}
				\chi_{S}^{s}(\widetilde u) \;=\; \big(I_{\rm id}+s\,S\big)^{-1}(\widetilde u),
				\label{eq:induced_activation}
			\end{equation}
			evaluated at the step size $s>0$ of that substep; when $S=\partial_v(R+I_\Sigma)$ and $s=\Delta t$ this is $\prox_{\Delta t(R+I_\Sigma)}$.
		\end{enumerate}
		In particular, the activation function is fully determined by the regularizer and the feasibility constraint of the variational model.
	\end{principle}
	
	In practice, to keep the resolvent easy to evaluate, we assign the regularizer and the constraint to separate substeps and take $S=C\partial_v R$ or $S=C\partial_v I_{\Sigma}$ for some constant $C>0$, so that each layer realizes a single, simple activation.
	
	Throughout, the subscript of $\chi$ names the \emph{operator} whose resolvent is taken and the
	superscript the step size actually used, as in \eqref{eq:induced_activation}. Only two instances
	occur in this paper. For the regularizer,
	\begin{align}
		\chi_R^{s}(\widetilde u)\;:=\;\chi_{\partial_v R}^{s}(\widetilde u)\;&=\;\big(I_{\rm id}+s\,\partial_v R\big)^{-1}(\widetilde u)\nonumber\\
		&=\;\prox_{sR}(\widetilde u),
		\label{eq:chi_R}
	\end{align}
	where the step is $s=\Delta t$ for the prototype \eqref{eq.hybrid.solver} and $s=\eta\Delta t$ for
	a substep of Algorithm~\ref{alg.split} carrying the factor $\eta$. For the constraint,
	\begin{align}
		\chi_\Sigma(\widetilde u)\;:=\;\chi_{\partial_v I_\Sigma}^{s}(\widetilde u)\;&=\;\big(I_{\rm id}+s\,\partial_v I_\Sigma\big)^{-1}(\widetilde u)\nonumber\\
		&=\;\mathrm{proj}_\Sigma(\widetilde u),
		\qquad s>0,
		\label{eq:chi_Sigma}
	\end{align}
	since $s\,I_\Sigma=I_\Sigma$ for any $s>0$. This is why $\chi_\Sigma$ carries no superscript: the
	projection does not depend on the step size, whereas $\chi_R^{s}$ does. The principle subsumes a wide range of activations under a single variational origin:
	\begin{itemize}
		\item $\Sigma=[0,1]$ $\;\Rightarrow\;$ $\chi_\Sigma$ is the projection onto $[0,1]$, equivalent to clipped ReLU \eqref{eq:clipped_relu}.
		\item $R$ = entropy on the simplex $\;\Rightarrow\;$ $\chi_R^{s}$ is a regularized sigmoid (PottsMGNet \cite{tai2024pottsmgnet}).
		\item $R = \lambda\|\cdot\|_1$ in some transform domain $\;\Rightarrow\;$ $\chi_R^{s}$ is soft-thresholding in that domain.
		\item $R$ = double-well potential $\;\Rightarrow\;$ $\chi_R^{s}$ is a cubic resolvent (Double-well Net \cite{liu2024double}).
		\item $R = \lambda\int|\nabla v|$ $\;\Rightarrow\;$ $\chi_R^{s}$ is the TV proximal operator, itself implementable as a small primal--dual or operator-splitting subnetwork (Section~\ref{sec.J.tv}).
	\end{itemize}
	We will exploit each of these in Sections~\ref{sec.library}--\ref{sec.unification}.

	The resolvent in (\ref{eq.block.solver}) is the same object that plug-and-play methods \cite{venkatakrishnan2013plug,zhang2021plug} replace by a learned denoiser. VNNs go the opposite direction: instead of replacing the resolvent by a black-box network, we \emph{realize} the resolvent as an explicit, interpretable activation derived from $(R,\Sigma)$, and learn the surrounding linear weights and any data-adaptive parameters of $R$ itself. Algorithm unrolling \cite{yang2018admm} can be viewed as the special case of VNNs in which the controls $W,d$ are absent and only the parameters of a fixed iterative algorithm are learned.

	\section{A library of regularizer-induced activations}
	\label{sec.library}
	
	We now compute the activations $\chi_R^{\Delta t}$ and $\chi_\Sigma$ for a range of regularizers and constraints.  Each row of Table~\ref{tab:library} corresponds to a different VNN instance. Several rows match standard or recent networks; several others (TV, nonlocal TV, DCT) yield genuinely new activations and are the basis of the experiments in Section~\ref{sec.experiment}.
	
	\begin{table*}[t]
		\centering
		\caption{Library of regularizer-induced activations. Each row gives a regularizer/constraint, the corresponding activation function, and the network that VNNs reduces to. The first four rows recover existing networks (Section~\ref{sec.unification}); the last three are the new instantiations developed in this paper.}
		\small
		\begin{tabular}{l p{4.3cm} p{3cm}}
			\toprule
			$\Sigma$/R &  Induced activation & Resulting VNN \\
			\midrule
			$\Sigma$ & &\\
			\midrule
			$[0,+\infty)$& ReLU & Vanilla CNN/UNet (Sec.~\ref{sec.uni.cnn})\\
			$[0,1]$ & clipped linear (two-layer ReLU) & box-constrained CNN/UNet (Sec.~\ref{sec.uni.cnn}) \\
			\midrule
			$R$ & & \\
			\midrule
			$\varepsilon\!\int (v\ln v + (1-v)\ln(1-v))d\xb$ &  regularized sigmoid (fixed-point) & PottsMGNet (Sec.~\ref{sec.unification.potts}) \\
			$\frac{\eta}{\varepsilon}\!\int v^2(1-v)^2d\xb$ &  cubic resolvent (fixed-point) & Double-well Net (Sec.~\ref{sec.unification.dwn}) \\
			$\lambda\!\int|\nabla v|d\xb$ &  TV-prox (primal--dual/operator-splitting subnetwork) & VNN--TV (Sec.~\ref{sec.J.tv}) \\
			$\lambda\!\int|\nabla_\kappa v|\,d\xb$ &  nonlocal TV-prox (Chambolle proj.) & VNN--NLTV (Sec.~\ref{sec.J.nlTV}) \\
			$\lambda\sum_k\!\int\kappa|\mathcal C(v_k)|d\xb$ &  DCT-domain soft-thresholding & VNN--CT (Sec.~\ref{sec.J.CT}) \\
			\bottomrule
		\end{tabular}
		
		\label{tab:library}
	\end{table*}
	
	In all instantiations below we adopt the standard image-processing fidelity and feasibility set
	\begin{equation}
		F(v)=\tfrac12\!\int_\Omega |\bar{A}v-f|^2\,d\xb,\ \Sigma=\{v: v(\xb)\in[0,1]\},
		\label{eq:F_Sigma}
	\end{equation}
	where $\bar{A}$ is some linear operator. It corresponds to image denoising when $\bar{A}=I_{\rm id}$, image deblurring when $\bar{A}$ is some blurring kernel, and image inpainting when $\bar{A}$ is a mask.
	With this choice, two activations arise from the nonlinear substeps: the projection $\chi_\Sigma=\prox_{I_{[0,1]}}$ onto the box $[0,1]$, and the proximal operator $\chi_R^{\Delta t}=\prox_{\Delta t R}$ of the regularizer. The two act at different substeps, as described in Section~\ref{sec.implementation}.
	
	\subsection{Nonnegativity constraint: ReLU}
	For $\Sigma=[0,+\infty)$,
	\begin{equation}
		\chi_\Sigma(\widetilde u) = \prox_{I_{[0,+\infty)}}(\widetilde u) = \max(\widetilde u,0) = \ReLU(\widetilde u),
		\label{eq:relu}
	\end{equation}
	which is exactly the ReLU activation. Together with the multigrid hybrid splitting \cite{tai2024pottsmgnet,tai2025mathematical}, this recovers the simplest vanilla encoder--decoder CNN/UNet as a VNN with $R\equiv 0$ (Section~\ref{sec.uni.cnn}).

	\subsection{Box constraint: clipped ReLU}
	For $\Sigma=[0,1]$,
	\begin{align}
		\chi_\Sigma(\widetilde u) = \prox_{I_{[0,1]}}(\widetilde u) &= \min(\max(\widetilde u,0),1)\nonumber\\
		& = \ReLU(1-\ReLU(1-\widetilde u)),
		\label{eq:clipped_relu}
	\end{align}
	which is the clipped-ReLU activation, expressed here as a composition of two ReLUs.
	
	\subsection{Total variation: VNN--TV}
	\label{sec.J.tv}
	The total variation (TV) of an image $u$ is defined by
	\begin{align}
		R(u)=\lambda\int_{\Omega} |\nabla u|\,d\xb,
		\label{eq.tv}
	\end{align}
	where $\lambda>0$ is a weight parameter. Substituting \eqref{eq.tv} into the
	resolvent step of \eqref{eq.block.solver}, the induced activation
	$u=\chi_R^{\Delta t}(\widetilde u)$ is the solution of the ROF-type
	subproblem
	\begin{align}
		u=\argmin_v \left[\Delta t\,\bar{\lambda}\int_{\Omega}|\nabla v|\,d\xb
		+ \frac{1}{2}\int_{\Omega} |v-\widetilde{u}|^2\,d\xb \right],
		\label{eq.sub.tv}
	\end{align}
	where $\bar{\lambda}>0$ is a constant determined by $\lambda$ and by the decomposition strategy applied to $G_{\rm nln}$. Problem \eqref{eq.sub.tv}
	does not admit a closed-form solution, so it must be solved by an iterative method. We consider two such inner solvers: a primal--dual algorithm and an operator-splitting algorithm. In either case the resulting iteration is a structured subnetwork that plays the role of the activation function in the corresponding layer of VNN--TV.
	
	\subsubsection*{A primal--dual solver for \eqref{eq.sub.tv}}
	We follow the primal--dual algorithm of \cite{chambolle2011first}. Initialize
	$w^0=\widetilde{u}$, $\pb^0=\nabla w^0$, and $\bar{w}^0=w^0$. For step sizes
	$\tau_1,\tau_2>0$, the iterates are updated as
	\begin{align}
		\begin{cases}
			\displaystyle \pb^{k+1}
			=\frac{\pb^k+\tau_1\nabla \bar{w}^k}
			{\max\!\bigl\{1,\;|\pb^k+\tau_1\nabla \bar{w}^k|\bigr\}},\\[8pt]
			\displaystyle w^{k+1}
			=\frac{\Delta t\,\bar{\lambda}(w^k+\tau_2\,\nabla\!\cdot\pb^{k+1})
				+\tau_2\,\widetilde{u}}
			{\Delta t\,\bar{\lambda}+\tau_2},\\[8pt]
			\displaystyle \bar{w}^{k+1}=2w^{k+1}-w^k.
		\end{cases}
		\label{eq.primaldual}
	\end{align}
	The activation output $u$ is taken as the converged $w^k$.
	
	\subsubsection*{An operator-splitting solver for \eqref{eq.sub.tv}}
	An alternative is the operator-splitting algorithm of \cite{deng2019new}.
	Introducing an auxiliary variable $\pb\in\RR^2$, we reformulate
	\eqref{eq.sub.tv} as
	\begin{align}
		\min_{\pb} \left[ \Delta t\,\bar{\lambda} \int_{\Omega} |\pb|\,d\xb
		+ \frac{1}{2}\int_{\Omega} |v_{\pb}-\widetilde{u}|^2\,d\xb\right],
		\label{eq.sub.tv.p}
	\end{align}
	where $v_{\pb}$ is determined by $\pb$ through the Neumann problem
	\begin{align}
		\begin{cases}
			\nabla^2 v_{\pb}= \nabla\cdot \pb &\text{in } \Omega,\\
			\partial_{\bm n} v_{\pb} = 0 &\text{on } \partial\Omega,\\
			\displaystyle\int_{\Omega} v_{\pb}\,d\xb
			=\int_{\Omega} \widetilde{u}\,d\xb,
		\end{cases}
	\end{align}
	with $\bm n$ the outer unit normal to $\partial\Omega$. Splitting the energy
	in \eqref{eq.sub.tv.p} into
	\begin{align}
		J_1(\pb)=\Delta t\,\bar{\lambda} \int_{\Omega} |\pb|\,d\xb,
		\ 
		J_2(\pb)=\frac{1}{2}\int_{\Omega} |v_{\pb}-\widetilde{u}|^2\,d\xb,
	\end{align}
	we initialize $\pb^0=\nabla \widetilde{u}$ and apply the Lie splitting scheme
	\begin{align}
		\begin{cases}
			\dfrac{\pb^{k+1/2}-\pb^k}{\tau}
			+\partial_{\pb} J_1(\pb^{k+1/2})\ni \mathbf{0},\\[8pt]
			\dfrac{\pb^{k+1}-\pb^{k+1/2}}{\tau}
			+ \partial_{\pb}J_2(\pb^{k+1})=\mathbf{0},
		\end{cases}
		\label{eq.sub.tv.p.update}
	\end{align}
	where $\tau>0$ is an artificial step size.
	The first substep of \eqref{eq.sub.tv.p.update} admits the closed-form
	vectorial soft-thresholding solution
	\begin{align}
		\pb^{k+1/2}=\max\!\left\{0,\;
		1-\frac{\tau\,\Delta t\,\bar{\lambda}}{|\pb^k|}\right\}\pb^k.
		\label{eq.os.p}
	\end{align}
	For the second substep, we write $\pb^{k+1}=\nabla w^{k+1}$ with $w^{k+1}$
	solving the Poisson equation
	\begin{align}
		-\nabla^2 w^{k+1}+\tau\, w^{k+1}
		=-\nabla\!\cdot\pb^{k+1/2} +\tau\,\widetilde{u}.
		\label{eq.os.u}
	\end{align}
	The activation output $u$ is taken as the converged $w^k$.
	
	In either implementation, the activation function of VNN--TV is itself a
	small \emph{structured algorithm}: a few iterations of \eqref{eq.primaldual},
	or of \eqref{eq.os.p}--\eqref{eq.os.u}, embedded as a subnetwork at every
	nonlinear substep. This is a concrete realization of
	Principle~\ref{prin:activation}: the regularizer \eqref{eq.tv} induces not
	only the form of the activation but also the inner mini-algorithm used to
	evaluate it.
	
	\subsection{Nonlocal total variation: VNN--NLTV}
	\label{sec.J.nlTV}
	Nonlocal total variation, introduced in \cite{gilboa2009nonlocal}, generalizes
	TV by penalizing differences between distant pixels weighted by a similarity
	kernel. It is particularly effective at restoring nonlocal and repetitive
	structures, where local TV tends to oversmooth.
	For an image $u$, the nonlocal TV regularizer is defined by
	\begin{align}
		R(u) = \lambda
		\int_{\Omega}\Bigl(\int_{\Omega}
		\kappa(\xb,\yb)\,|u(\yb) - u(\xb)|^2\,d\yb\Bigr)^{1/2}d\xb,
		\label{eq.nltv}
	\end{align}
	where $\lambda>0$ is a weight parameter and
	$\kappa:\Omega\times\Omega\to\RR_{\ge 0}$ is a nonlocal weight function
	measuring patch similarity between the points $\xb$ and $\yb$. With
	this choice, the resolvent step in \eqref{eq.block.solver} produces the
	activation $u=\chi_R^{\Delta t}(\widetilde u)$ given by
	\begin{align}
		&u=\nonumber\\
		&\argmin_v \bigg[
		\Delta t\,\bar{\lambda}
		\int_{\Omega}\Bigl(\int_{\Omega}
		\kappa(\xb,\yb)\,|v(\yb) - v(\xb)|^2\,d\yb\Bigr)^{1/2}d\xb\nonumber\\
		&+ \frac{1}{2}\int_{\Omega} |v-\widetilde{u}|^2\,d\xb \bigg],
		\label{eq.sub.nltv}
	\end{align}
	where $\bar{\lambda}>0$ is a constant depending on $\lambda$ and on the
	decomposition strategy applied to $G_{\rm nln}$.

	We first define some nonlocal operators, including nonlocal weight, gradient, and divergence.
	Let $P_{\xb}$ denote a patch centered at $\xb$. For each pair $(\xb,\yb)\in
	\Omega\times\Omega$, the similarity weight is computed as
	\begin{align}
		\kappa(\xb,\yb) =
		\frac{\exp\bigl(-\|P_{\xb} - P_{\yb}\|^2/h^2\bigr)}
		{\displaystyle\int_{\Omega}
			\exp\bigl(-\|P_{\xb} - P_{\zb}\|^2/h^2\bigr)\,d\zb},
		\label{eq.sub.nltv.kappa}
	\end{align}
	where $h>0$ is a bandwidth parameter. Following \cite{gilboa2009nonlocal},
	for a scalar function $u:\Omega\to\RR$ and a vector-valued function
	$p:\Omega\times\Omega\to\RR$, we define the nonlocal gradient, divergence,
	and pointwise norm by
	\begin{align*}
		&\nabla_{\kappa}u(\xb,\yb)
		=\bigl(u(\yb)-u(\xb)\bigr)\sqrt{\kappa(\xb,\yb)},\\
		&\diver_{\kappa} p(\xb)\\
		&= \int_{\Omega} \Bigl(p(\xb,\yb)\sqrt{\kappa(\xb,\yb)}-p(\yb,\xb)\sqrt{\kappa(\yb,\xb)}\Bigr)\,d\yb,\\
		&|p|(\xb)=\sqrt{\int_{\Omega} |p(\xb,\yb)|^2\,d\yb}.
	\end{align*}
	With these operators, \eqref{eq.nltv} is, by definition,
	$R(u)=\lambda\int_{\Omega}|\nabla_{\kappa}u|(\xb)\,d\xb$, exposing its
	formal analogy with (isotropic) local TV.

	Problem \eqref{eq.sub.nltv} has the structure of a (nonlocal) ROF model,
	and we solve it by the projection-type algorithm of
	\cite{chambolle2004algorithm} adapted to the nonlocal operators above.
	Let $p:\Omega\times\Omega\to\RR$ be the dual variable. Initialize $p^0=0$.
	Given $p^k$, update $p^{k+1}$ via
	\begin{align}
		\begin{cases}
			\widetilde{p}^{k+1}(\xb,\yb)
			=\nabla_{\kappa}\!\Bigl(\diver_{\kappa}(p^k)
			-\widetilde{u}/(\Delta t\,\bar{\lambda})\Bigr)(\xb,\yb),\\[6pt]
			p^{k+1}(\xb,\yb)
			=\dfrac{p^k(\xb,\yb)+\tau\,\widetilde{p}^{k+1}(\xb,\yb)}
			{1+\tau\,|\widetilde{p}^{k+1}|(\xb)},
		\end{cases}
		\label{eq.J.nltv.proj}
	\end{align}
	where $\tau>0$ is an artificial step size. Denote the converged dual
	variable by $p^*$. The activation output is recovered as
	\begin{align}
		u=\widetilde{u}-\Delta t\,\bar{\lambda}\,\diver_{\kappa}(p^*).
		\label{eq.J.nltv.u}
	\end{align}
	
	As in VNN--TV, the activation function of VNN--NLTV is itself a small
	structured algorithm: a few iterations of \eqref{eq.J.nltv.proj} followed
	by the linear correction \eqref{eq.J.nltv.u}, embedded as a subnetwork
	at every nonlinear substep. The kernel $\kappa$ in \eqref{eq.sub.nltv.kappa}
	is computed from the input image, so the activation is itself
	\emph{data-adaptive}, providing a concrete instance of the VNN--I
	construction in which the regularizer carries problem-specific structure
	learned from $f$. One can also set $\kappa$ to be a learnable function from training data, leading to a concrete instance of the VNN--III construction.
	
	\subsection{Cosine-transform sparsity: VNN--CT}
	\label{sec.J.CT}
	Sparsity in the discrete cosine transform (DCT) domain is a classical and
	highly effective image prior: natural image patches admit sparse DCT
	representations, a property exploited in JPEG compression and, more
	recently, as a regularizer for image inpainting~\cite{paulino2021image}.
	Here we use it as a denoising prior. We first describe the regularizer in
	the continuous (cosine-transform) setting; its discrete (DCT) implementation
	is detailed in Section~\ref{sec.dct}.
	
	The cosine-transform regularizer is patch-based. Given an image $u$, partition
	it into $K$ non-overlapping patches $\{u_k\}_{k=1}^K$ of identical size that tile
	$\Omega$. After
	shifting, all patches share a common spatial domain $\bar{\Omega}$, and we
	denote by $\mathcal{C}(\cdot)$ the \emph{orthonormal} cosine transform, with associated frequency
	domain $\bar{\Omega}_c$. 
	The regularizer is
	\begin{align}
		R(u;\kappa)=\lambda\sum_{k=1}^K\int_{\bar{\Omega}_c}
		\kappa(\zb)\,\bigl|\mathcal{C}(u_k)(\zb)\bigr|\,d\zb,
		\label{eq.ct}
	\end{align}
	where $\lambda>0$ is a weight parameter and $\kappa:\bar{\Omega}_c\to\RR_{\ge 0}$
	is a frequency-dependent weight to be learned from the data. Treating $\kappa$
	as a learnable function, together with the introduction of control variables, makes \eqref{eq.ct} a data-adaptive prior in the
	sense of VNN--III: the network can emphasize or attenuate specific
	frequency bands depending on the input image $f$.
	
	Substituting \eqref{eq.ct} into the resolvent step of \eqref{eq.block.solver},
	the induced activation $u=\chi_R^{\Delta t}(\widetilde u)$ solves
	\begin{align}
		&u=\nonumber\\
		&\argmin_v \bigg[\Delta t\,\bar{\lambda}\sum_{k=1}^K
		\int_{\bar{\Omega}_c}\kappa(\zb)\,\bigl|\mathcal{C}(v_k)(\zb)\bigr|\,d\zb \nonumber
		\\
		&\hspace{0.5cm}+ \frac{1}{2}\int_{\Omega} |v-\widetilde{u}|^2\,d\xb \bigg],
		\label{eq.sub.ct}
	\end{align}
	where $\bar{\lambda}>0$ is a constant depending on $\lambda$ and on the
	decomposition strategy applied to $G_{\rm nln}$.

	The fidelity term in \eqref{eq.sub.ct} is expressed in the spatial domain
	while the regularization term lives in the frequency domain. The two
	terms are not directly comparable. Because the patches are non-overlapping
	and tile the image domain, the spatial fidelity term decouples across
	patches:
	\begin{equation}
		\frac{1}{2}\int_\Omega|v-\widetilde u|^2\,d\xb
		=\frac{1}{2}\sum_{k=1}^K\int_{\bar\Omega}|v_k-\widetilde u_k|^2\,d\xb.
	\end{equation}
	Applying Parseval's identity for the orthonormal cosine transform to each patch then yields
	\begin{align}
		&\frac{1}{2}\sum_{k=1}^K\int_{\bar\Omega}|v_k-\widetilde u_k|^2\,d\xb\nonumber\\
		&=\frac{1}{2}\sum_{k=1}^K\int_{\bar\Omega_c}
		\bigl|\mathcal{C}(v_k)(\zb)-\mathcal{C}(\widetilde u_k)(\zb)\bigr|^2 d\zb.
		\label{eq.ct.ident}
	\end{align}
	Substituting \eqref{eq.ct.ident} into \eqref{eq.sub.ct}, the problem reduces to
	\begin{align}
		&u= \nonumber\\
		&\argmin_v \sum_{k=1}^K\!\bigg(
		\Delta t\,\bar{\lambda}\!\!
		\int_{\bar{\Omega}_c}\!\kappa(\zb)\,\bigl|\mathcal{C}(v_k)(\zb)\bigr|\,d\zb \nonumber\\
		&\hspace{0.5cm}+\frac{1}{2}\!\!\int_{\bar{\Omega}_c}\!
		\bigl|\mathcal{C}(v_k)(\zb)-\mathcal{C}(\widetilde{u}_k)(\zb)\bigr|^2\!\,d\zb
		\bigg).
		\label{eq.sub.ct.fre}
	\end{align}
	Since the patches are non-overlapping and the cosine coefficients are
	decoupled across both patch index $k$ and frequency $\zb$, problem
	\eqref{eq.sub.ct.fre} separates into independent scalar problems and admits
	the closed-form soft-thresholding solution
	\begin{align}
		\mathcal{C}(u_k)(\zb)
		=\max\!\left\{0,\;
		1-\frac{\Delta t\,\bar{\lambda}\,\kappa(\zb)}
		{\bigl|\mathcal{C}(\widetilde{u}_k)(\zb)\bigr|}\right\}
		\mathcal{C}(\widetilde{u}_k)(\zb).
		\label{eq.sub.ct.sol}
	\end{align}
	The patch $u_k$ is then recovered by the inverse cosine transform, and
	the patches are restitched to form the image $u$.
	
	Equation \eqref{eq.sub.ct.sol} is a \emph{learned, frequency-dependent
		soft-thresholding}: the threshold $\Delta t\,\bar{\lambda}\,\kappa(\zb)$
	varies with frequency and is learned end-to-end from data. As in VNN--TV
	and VNN--NLTV, the activation function of VNN--CT is itself a structured
	algorithm derived from the regularizer~\eqref{eq.ct}: forward cosine
	transform on each patch, frequency-wise shrinkage by \eqref{eq.sub.ct.sol},
	inverse cosine transform, and patch restitching.
	
	\subsection{From a catalogue of activations to a catalogue of priors}
	\label{sec.novelty}
	
	In standard deep networks, activation functions are chosen from a small,
	fixed catalogue, including ReLU, sigmoid, and softmax. The choice is typically justified empirically rather than from
	properties of the task at hand.
	
	Principle~\ref{prin:activation} suggests a different reading of this
	catalogue. Through the resolvent identity~\eqref{eq:induced_activation},
	each standard activation can be identified with the proximal operator
	of a specific regularizer-feasibility pair $(R,\Sigma)$: ReLU with a
	non-negativity constraint, clipped ReLU with a box constraint, the
	regularized sigmoid with an entropic penalty on $[0,1]$, and
	soft-thresholding with an $\ell_1$ penalty in a transform domain
	(Sections~\ref{sec.unification.potts}--\ref{sec.uni.cnn}). Choosing an
	activation is implicitly choosing a prior.
	
	VNNs use this correspondence in the opposite direction: starting from a
	regularizer that reflects the desired prior, Principle~\ref{prin:activation}
	returns the corresponding activation. The activations derived in
	Sections~\ref{sec.J.tv}--\ref{sec.J.CT} from TV, nonlocal TV, and
	cosine-transform sparsity differ from the standard ones in that they are
	not pointwise scalar operations and admit no closed-form expression;
	each is evaluated by a short inner algorithm embedded as a subnetwork
	at every nonlinear substep. Section~\ref{sec.experiment} reports
	denoising experiments that examine the practical effect of this design.

	\section{Existing networks as VNN instances}
	\label{sec.unification}
	
	We now show that several existing interpretable networks are instances of VNNs, with their bespoke architectures and activations recovered automatically by Principle~\ref{prin:activation}.
	
	\subsection{PottsMGNet \cite{tai2024pottsmgnet} as a VNN--I instance}
	\label{sec.unification.potts}
	In PottsMGNet, one considers the relaxed version of the Potts model:
	\begin{align}
		\min_v \bigg[&\int_{\Omega} gvd\xb + \varepsilon\int_{\Omega} (v\ln v + (1-v)\ln (1-v)) d\xb \nonumber\\
		&+ \eta \int_{\Omega} v (G_{\sigma}*(1-v))d\xb\bigg],
	\end{align}
	where $g(\xb)$ is a function of $\xb$, $\varepsilon$ is a small constant, $G_{\sigma}$ is the Gaussian kernel with variance $\sigma^2$, and $\eta$ is a weight parameter.
	After taking variation, we get
	\begin{align}
		\partial_v E(u)=\varepsilon \ln \frac{u}{1-u} + \eta G_{\sigma}*(1-2u)+g.
	\end{align}
	Since $g$ is only a function of $\xb$, it can be absorbed by the control variable $d$ in (\ref{eq:full_controlled_flow}). Ignoring $g$, the decomposition (\ref{eq.decom.partialE}) gives
	\begin{align}
		&G_{\rm nln}(u)=\varepsilon \ln \frac{u}{1-u},\ G_{\rm ln}(u)=-2\eta G_{\sigma}*u, \nonumber \\
		&G_{\rm const}=\eta G_{\sigma}*\bone.
	\end{align}
	Principle~\ref{prin:activation} therefore gives the activation
	\begin{equation}
		\chi_R^{C\Delta t}(\widetilde u):\ \frac{u-\widetilde u}{C\Delta t}=-\varepsilon\ln\tfrac{u}{1-u}.
		\label{eq.pottsmgnet.s}
	\end{equation}
	In \cite{tai2024mathematical}, a fixed-point method is used to solve (\ref{eq.pottsmgnet.s}). Set $p^0=\widetilde{u}$. From $p^k$, one computes $p^{k+1}$ as
	\begin{align}
		p^{k+1}=\Sig\left( -\frac{1}{\varepsilon} \left( \frac{p^k-\widetilde{u}}{C\Delta t}\right) \right),
	\end{align}
	where $\Sig(x)=\frac{1}{1+e^{-x}}$ is the sigmoid function.
	Then $u$ is set as the converged $p^k$. PottsMGNet is therefore the VNN--I instance with entropy regularizer; its activation is \emph{not chosen} but \emph{derived}.
	
	\subsection{Double-well Net \cite{liu2024double} as a VNN--II instance}
	\label{sec.unification.dwn}
	Double-well Net considers another relaxed version of the Potts model using the double-well potential
	\begin{align}
		\min_v \int_{\Omega} Q(f)vd\xb +\eta\int_{\Omega} \left(\frac{\varepsilon}{2}|\nabla v|^2 + \frac{1}{\varepsilon}v^2(1-v)^2\right)d\xb,
	\end{align}
	where $Q(f)$ is an operator mapping $f$ to a function of $\xb$, which is to be learned, and $\eta$ is a weight parameter. After taking variation, we get
	\begin{align}
		\partial_v E(u)=Q(f)- \eta \varepsilon\nabla^2 u + \frac{2\eta}{\varepsilon}(2u^3-3u^2+u).
	\end{align}
	We parameterize operator $Q$ by a subnetwork $\Pi_{\theta}$. The decomposition (\ref{eq.decom.partialE}) yields
	\begin{align}
		&G_{\rm nln}(u)=\frac{2\eta}{\varepsilon}(2u^3-3u^2+u),\ G_{\rm ln}(u)=- \eta \varepsilon\nabla^2 u,\nonumber\\ 
		&G_{\rm const}(f,\Pi_{\theta}(f))=\Pi_{\theta}(f).
	\end{align}
	Principle~\ref{prin:activation} predicts the cubic-resolvent activation
	\begin{equation}
		\frac{u-\widetilde u}{C\Delta t}=-\frac{2\eta}{\varepsilon}(2u^3-3u^2+u).
		\label{eq.double.s}
	\end{equation}
	Similar to (\ref{eq.pottsmgnet.s}), a fixed-point iteration is used to solve (\ref{eq.double.s}). Initialize $p^0=\Sig(\widetilde{u}-0.5)$. Given $p^k$, one updates $p^{k+1}$ as
	\begin{align}
		p^{k+1}=\frac{1}{1+\alpha}(\widetilde{u}-\alpha(2(p^k)^3-3(p^k)^2))
	\end{align}
	with $\alpha=2C\Delta t\eta/\varepsilon$. Then $u$ is set as the converged $p^k$.

	In \cite{liu2024double}, $\Pi_{\theta}$ is chosen as a UNet type network. Although control variables are introduced in the control problem in \cite{liu2024double}, the number of parameters in the control variables is negligible compared to those in $\Pi_{\theta}$, and in our experiments the control variables have marginal influence on the segmentation result. Double-well Net is therefore the VNN--II instance with double-well regularizer.
	
	\subsection{ReLU and box-constrained CNNs/UNets as VNN--I instances}
	\label{sec.uni.cnn}
	With $R\equiv 0$ and $\Sigma=[0,+\infty)$ or $\Sigma=[0,1]$, the activation reduces to ReLU (\ref{eq:relu}) or clipped ReLU \eqref{eq:clipped_relu}; utilizing a multigrid V-cycle decomposition \cite{tai2024mathematical} of the control variable gives a standard encoder--decoder structure. Vanilla CNN/UNet-style networks therefore lie in the VNN family with the trivial regularizer.

	Table~\ref{tab.VNN_sum} consolidates the unification: each prior network corresponds to a specific $(R,\Sigma)$ choice in our framework. 
	
	\begin{table*}[t!]
		\centering
		\caption{Existing networks (top) and the new instantiations of this paper (bottom) as instances of the VNNs framework. Each row corresponds to a choice of regularizer/constraint pair; the activation function is then determined by Principle~\ref{prin:activation}.}
		\begin{tabular}{l|l|l}
			\toprule
			Network/Model & $(R,\Sigma)$ & VNN type \\
			\midrule
			Vanilla CNN/UNet & $R=0$, $\Sigma=[0,+\infty)$ & VNN--I\\
			Box-constrained CNN/UNet & $R=0$, $\Sigma=[0,1]$ & VNN--I \\
			PottsMGNet \cite{tai2024pottsmgnet} & entropy, $\Sigma=[0,1]$ & VNN--I \\
			Double-well Net \cite{liu2024double} & double-well & VNN--II \\
			\midrule
			\textbf{VNN--TV} (Sec.~\ref{sec.J.tv}) & TV, $\Sigma=[0,1]$ & VNN--I \\
			\textbf{VNN--NLTV}, fixed $\kappa$ (Sec.~\ref{sec.J.nlTV}) & nonlocal TV, $\Sigma=[0,1]$ & VNN--I \\
			\textbf{VNN--NLTV}, learnable $\kappa$ (Sec.~\ref{sec.J.nlTV}) & nonlocal TV, $\Sigma=[0,1]$ & VNN--III \\
			\textbf{VNN--CT} (Sec.~\ref{sec.J.CT}) & DCT, $\Sigma=[0,1]$ & VNN--III \\
			\bottomrule
		\end{tabular}
		
		\label{tab.VNN_sum}
	\end{table*}
	
	\section{Spatial discretization}
	\label{sec.discretization}
	
	In this section we present the spatial discretization of the operators introduced in Section~\ref{sec.library} and describe how the corresponding subproblems are solved numerically.
	
	\subsection{Discrete operators and notation}
	Consider a rectangular image domain $\Omega$ discretized on an $N_1\times N_2$ pixel grid, and let $u$ be an image defined on $\Omega$. Given a choice of padding, we define the forward ($+$) and backward ($-$) finite-difference approximations of $\partial u/\partial x_1$ and $\partial u/\partial x_2$ as
	\begin{align*}
		&\partial_1^+u(i,j)=u(i+1,j)-u(i,j), \\
		&\partial_1^- u(i,j)=u(i,j)-u(i-1,j),\\
		&\partial_2^+ u(i,j)=u(i,j+1)-u(i,j), \\
		&\partial_2^- u(i,j)=u(i,j)-u(i,j-1).
	\end{align*}
	For any scalar-valued function $u$ and vector-valued function $\pb=(p_1,p_2)$, the corresponding forward and backward approximations of the gradient and divergence are
	\begin{align*}
		&\nabla^{\pm} u(i,j)=\bigl(\partial_1^{\pm}u(i,j),\partial_2^{\pm}u(i,j)\bigr),\\
		&\diver^{\pm}\pb(i,j)=\partial_1^{\pm}p_1(i,j) + \partial_2^{\pm} p_2(i,j).
	\end{align*}
	
	We fix the padding as follows, since the choice is what makes the discrete operators a
	genuine adjoint pair. The forward differences use Neumann (replicated) padding, so that
	\begin{align*}
		\partial_1^{+}u(N_1,j)=0,\qquad \partial_2^{+}u(i,N_2)=0,
	\end{align*}
	and the backward differences use zero padding, so that
	$\partial_1^{-}u(1,j)=u(1,j)$ and $\partial_2^{-}u(i,1)=u(i,1)$.
	The dual variable generated by~\eqref{eq.primaldual.dis} inherits
	$p_1(N_1,j)=p_2(i,N_2)=0$ from its initialization $\pb^0=\nabla^{+}w^0$ and retains it
	under the update, and on this admissible set the two operators satisfy the discrete
	adjoint identity
	\begin{align*}
		\langle \nabla^{+}u,\,\pb\rangle = -\langle u,\,\diver^{-}\pb\rangle,
	\end{align*}
	which is what the convergence of the solvers of Section~\ref{sec.J.tv} relies on. The same
	Neumann condition is used for the learnable $3\times3$ convolutions realizing $A^{j,l}_{k,s}$
	and $\widetilde A^{j,l}_{k,s}$, so that the affine and resolvent substeps of every layer are
	posed with a consistent boundary condition; zero padding there would instead impose a
	homogeneous Dirichlet condition on $\partial\Omega$ and introduce a boundary layer in the
	output.
	
	We further define the shift and identity operators by
	\begin{align*}
		(\cS_1^{\pm} u)(i,j)=u(i\pm1,j), \quad (\cS_2^{\pm} u)(i,j)=u(i,j\pm1),\quad (\cI u)(i,j)=u(i,j),
	\end{align*}
	and denote the discrete Fourier transform and its inverse by $\cF$ and $\cF^{-1}$, respectively. The shift operators act on the Fourier domain as
	\begin{align*}
		&\cF(\cS_1^{\pm}u)(i,j)=e^{\pm 2\pi \sqrt{-1}\,(i-1)/N_1}\,\cF(u)(i,j),\\
		&\cF(\cS_2^{\pm}u)(i,j)=e^{\pm 2\pi \sqrt{-1}\,(j-1)/N_2}\,\cF(u)(i,j).
	\end{align*}
	
	\subsection{Discretization of the total-variation solvers}
	The primal--dual algorithm~\eqref{eq.primaldual} is discretized as
	\begin{align}
		\begin{cases}
			\displaystyle \pb^{k+1}(i,j)=\\
			\hspace{0.5cm}\frac{\pb^k(i,j)+\tau_1\nabla^{+} \bar{w}^k(i,j)}{\max\bigl\{1,\,|\pb^k(i,j)+\tau_1\nabla^{+} \bar{w}^k(i,j)|\bigr\}},\\[6pt]
			\displaystyle w^{k+1}(i,j)=\\
			\hspace{0.5cm}\frac{\Delta t\,\bar{\lambda}\bigl(w^k(i,j)+\tau_2\diver^{-}\pb^{k+1}(i,j)\bigr)+\tau_2\,\widetilde{u}(i,j)}{\Delta t\,\bar{\lambda}+\tau_2},\\[6pt]
			\displaystyle \bar{w}^{k+1}(i,j)=2w^{k+1}(i,j)-w^k(i,j).
		\end{cases}
		\label{eq.primaldual.dis}
	\end{align}
	
	For the operator-splitting algorithm, we discretize~\eqref{eq.os.p} as
	\begin{align}
		\pb^{k+1/2}(i,j)=\max\!\left\{0,\,1-\frac{\tau\Delta t\,\bar{\lambda}}{|\pb^k(i,j)|}\right\}\pb^k(i,j),
		\label{eq.os.p.dis}
	\end{align}
	and discretize~\eqref{eq.os.u} as
	\begin{align*}
		&-\bigl(\partial_1^-\partial_1^+ + \partial_2^-\partial_2^+\bigr)w^{k+1} + \tau w^{k+1}\\
		&= -\bigl(\partial_1^- p_1^{k+1/2}+ \partial_2^- p_2^{k+1/2}\bigr) + \tau \widetilde{u}.
	\end{align*}
	Equivalently, in operator form,
	\begin{align}
		&-\bigl((\cI-\cS_1^-)(\cS_1^+-\cI)+(\cI-\cS_2^-)(\cS_2^+-\cI)\bigr)w^{k+1} \nonumber\\
		&\hspace{2cm}+ \tau w^{k+1}=g,
		\label{eq.os.u.dis}
	\end{align}
	with $g=-\bigl(\partial_1^- p_1^{k+1/2}+ \partial_2^- p_2^{k+1/2}\bigr) +\tau \widetilde{u}$.
	Applying the Fourier transform to both sides of~\eqref{eq.os.u.dis} yields
	\begin{align}
		\alpha\,\cF(w^{k+1})=\cF(g),
	\end{align}
	where
	\begin{align*}
		&\alpha=\tau-2(\cos \xi_i+\cos \eta_j-2),\\
		&\xi_i=\frac{2\pi(i-1)}{N_1},\quad \eta_j=\frac{2\pi(j-1)}{N_2},
	\end{align*}
	for $i=1,\ldots,N_1$ and $j=1,\ldots,N_2$. The update is then computed as
	\begin{align}
		w^{k+1}=\real\!\left(\cF^{-1}\!\left(\frac{\cF(g)}{\alpha}\right)\right),
		\label{eq.os.fft}
	\end{align}
	where $\real(\cdot)$ denotes the real part of its argument.
	
	\subsection{Discretization of the nonlocal total-variation solver}
\begin{figure}[t!]
		\centering
		\begin{tabular}{cc}
			$a=1$ & $a=2$ \\
			\includegraphics[width=0.2\textwidth]{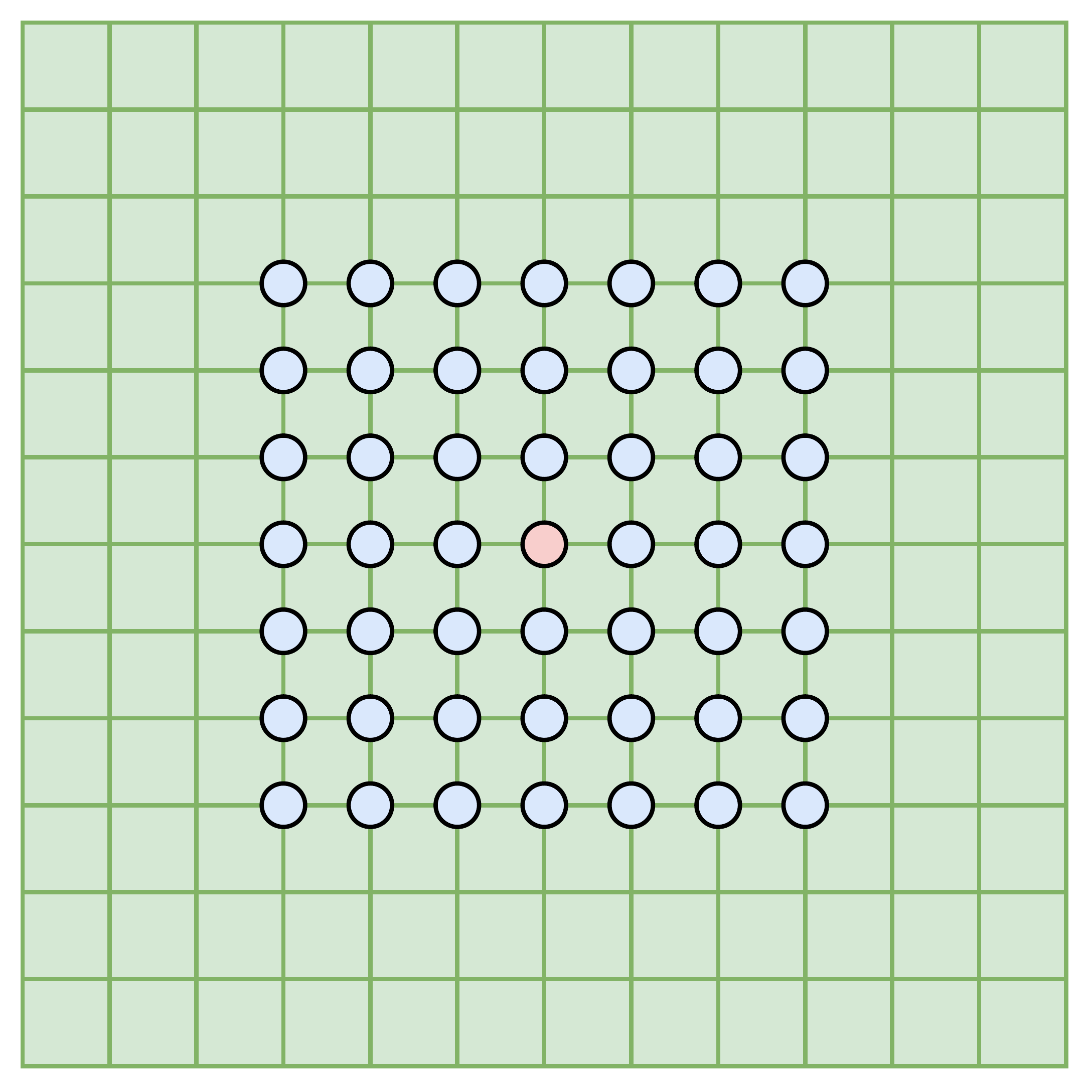} &
			\includegraphics[width=0.2\textwidth]{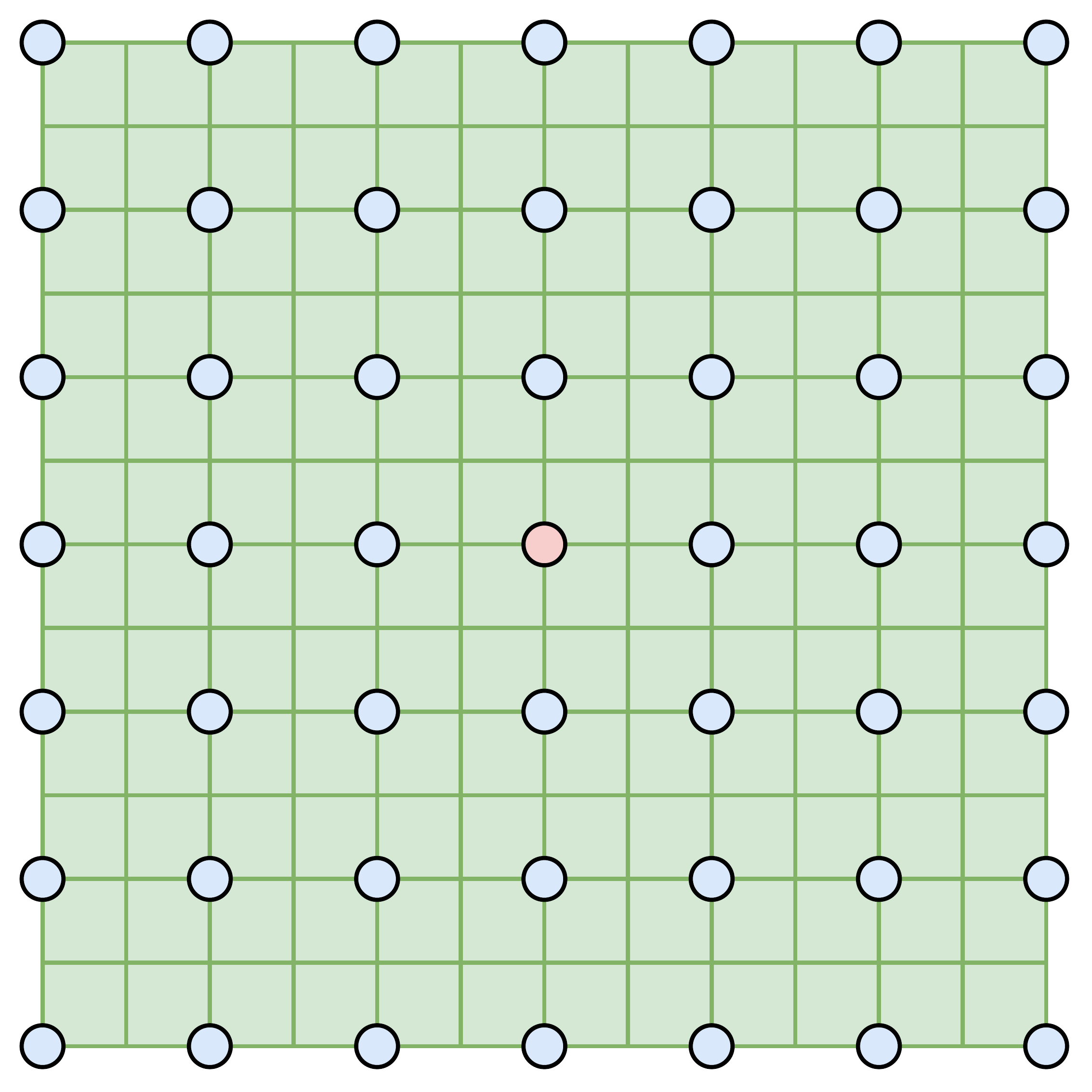}
		\end{tabular}
		\caption{Visualization of the neighbor sets~\eqref{eq.nltv.neighbor} used by the nonlocal TV regularizer. Red dots denote the center pixel $\xb$, and blue dots denote its selected neighbors.}
		\label{fig.nltv.neighbor}
	\end{figure}

	For computational efficiency, we restrict the nonlocal operators to a neighborhood of each pixel. Let $\xb=(i,j)$ be a pixel and $\cN_{\xb}=\{\yb_1,\ldots,\yb_m\}$ be its set of neighbors.
	The discrete weight function is defined as
	\begin{align}
		&\kappa(\xb,\yb) = \nonumber\\
		&\begin{cases}
			\displaystyle\frac{\exp\!\left(-\|P_{\xb} - P_{\yb}\|^2/h^2\right)}{\sum_{\zb\in \cN_{\xb}} \exp\!\left(-\|P_{\xb} - P_{\zb}\|^2/h^2\right)} & \text{if } \yb\in \cN_{\xb},\\[8pt]
			0 & \text{otherwise},
		\end{cases}
		\label{eq.nltv.kappa.dis}
	\end{align}
	where $P_{\xb}$ denotes the patch centered at $\xb$ and $h>0$ is a bandwidth parameter. The nonlocal gradient, divergence, and pointwise norm are then given by
	\begin{align*}
		&\nabla_{\kappa} u(\xb,\yb)=(u(\yb)-u(\xb))\sqrt{\kappa(\xb,\yb)}, \quad \yb\in \cN_{\xb},\\
		&\diver_{\kappa} \pb(\xb)=\\
		&\sum_{\yb\in \cN_{\xb}}\Bigl(p(\xb,\yb)\sqrt{\kappa(\xb,\yb)}-p(\yb,\xb)\sqrt{\kappa(\yb,\xb)}\Bigr),\\
		&|p|(\xb)=\sqrt{\sum_{\yb\in \cN_{\xb}} |p(\xb,\yb)|^2}.
	\end{align*}
	We then apply these discrete nonlocal operators in~\eqref{eq.J.nltv.proj} and~\eqref{eq.J.nltv.u} to compute $u$.
	In our experiments, we use the neighbor set
	\begin{align}
		\cN_{\xb}^a=\bigl\{&(i',j'):\,(i',j')=(i+a\zeta_i,\,j+a\zeta_j),\nonumber\\ 
		&|\zeta_i|,|\zeta_j|\leq 3,\ (i',j')\neq (i,j)\bigr\},
		\label{eq.nltv.neighbor}
	\end{align}
	with $a=1$ and $a=2$. Both choices yield $48$ neighbors: $\cN_{\xb}^1$ corresponds to a $7\times 7$ window, while $\cN_{\xb}^2$ corresponds to a $13\times 13$ window with stride $2$. The two sets are illustrated in Figure~\ref{fig.nltv.neighbor}.
	
	\subsection{Discretization of the cosine-transform solver}
	\label{sec.dct}
	Let $\cD$ denote the \emph{orthonormal} discrete cosine transform (DCT); the orthonormal
	normalization is required so that the discrete counterpart of \eqref{eq.ct.ident} holds
	exactly. The energy~\eqref{eq.sub.ct.fre} is discretized as
	\begin{align}
		&u=\nonumber\\
		&\argmin_v\;\sum_{k=1}^K\sum_{i,j}\!\bigg(\Delta t\,\bar{\lambda}\,\kappa_{i,j}\,\bigl|\bigl(\cD(v_k)\bigr)_{i,j}\bigr| \nonumber\\
		&\hspace{1cm}+ \tfrac{1}{2}\bigl(\cD(v_k)-\cD(\widetilde{u}_k)\bigr)_{i,j}^{2}\bigg),
		\label{eq.u.cos.mid}
	\end{align}
	and the update~\eqref{eq.sub.ct.sol} is discretized as
	\begin{align}
		\bigl(\cD(u_k)\bigr)_{i,j}
		=\max\!\left\{0,\,1-\frac{\Delta t\,\bar{\lambda}\,\kappa_{i,j}}{\bigl|\bigl(\cD(\widetilde{u}_k)\bigr)_{i,j}\bigr|}\right\}\bigl(\cD(\widetilde{u}_k)\bigr)_{i,j}.
	\end{align}

	\section{
		Encoder--decoder architecture is a multigrid V-cycle discretization 
	}
	\label{sec.implementation}
	In this section we will show that the encoder--decoder architecture is a multigrid V-cycle discretization of the linear control operator $W(t)\,u+d(t)$, and we will describe how to implement the controlled gradient flow~\eqref{eq:full_controlled_flow} using a hybrid splitting scheme. One central thing we need to do is to further decompose the operators presented in Section~\ref{sec.general.split} with the multigrid technique. 
	To make the presentation clear, we will take 
	\begin{equation}
		F(v)=\tfrac12\!\int_\Omega |v-f|^2\,d\xb,\qquad \Sigma=\{v: v(\xb)\in[0,1]\},
		\label{eq:F_Sigma1}
	\end{equation}
	and $R(\cdot)$ as one of the regularizers in Section~\ref{sec.library} as an example. The generalization to other choices of $F$ and $\Sigma$ is straightforward.
	
	A key structural observation is that the encoder--decoder (such as UNet) architecture is precisely a multigrid V-cycle discretization of the linear control operator $W(t)\,u+d(t)$: the encoder is the downward (fine-to-coarse) half of the V-cycle and the decoder its upward (coarse-to-fine) half, the two together going gradually from the finest grid to the coarsest grid and back. Consequently, in our implementation we take $W$ as a convolutional control variable, decompose it by a multigrid technique, and adopt the hybrid splitting \cite{tai2024pottsmgnet} to discretize the controlled gradient flow~\eqref{eq:full_controlled_flow}. We summarize the construction here; full details on the decomposition and the resulting algorithm can be found in~\cite{tai2024pottsmgnet} and are reproduced in the appendix for completeness.
	
	The basic building block is a single two-step scheme~\eqref{eq.block}---an explicit affine update followed by the model-derived resolvent activation---which constitutes one network layer. The multigrid V-cycle and the hybrid splitting then determine how many such layers are used and how they are arranged, in three steps.
	
	\emph{(i) Multigrid decomposition.} We introduce $J$ nested grids $\mathcal{T}^1,\dots,\mathcal{T}^J$, from the finest $\mathcal{T}^1$ to the coarsest $\mathcal{T}^J$, obtained by successive coarsening. The control $W(\xb,t)$ and $d(t)$, and the nonlinear part $G_{\rm nln}$ of the model gradient, are decomposed into components supported on these grids, and on grid $\mathcal{T}^j$ into $c_j$ subsets of components; these subsets become channels at level $j$. This refines the block decomposition \eqref{eq.decom.1}--\eqref{eq.decom.3} of Section~\ref{sec.general.split}: there the control was pooled with the linear and constant parts of the model gradient into $A_k$ and $b_k$, whereas here only the control is spread across the hierarchy, and $G_{\rm ln}$, $G_{\rm const}$ are kept aside and applied once, as in \eqref{eq.postcycle}.
	
	\emph{(ii) The two halves of a V-cycle.} One V-cycle visits the grids from fine to coarse and back, $\mathcal{T}^1\!\to\!\cdots\!\to\!\mathcal{T}^J\!\to\!\cdots\!\to\!\mathcal{T}^1$, and therefore consists of a downward (fine-to-coarse) sweep and an upward (coarse-to-fine) sweep. The control and the nonlinear part are distributed between these two halves,
	\begin{align}
		W = A+\widetilde A + A^*,\qquad
		d = b+\widetilde b + b^*,\qquad
		G_{\rm nln} = S+\widetilde S+S^{*},
		\label{eq.decom.V}
	\end{align}
	where $(A,b,S)$ form the downward-sweep (encoder) half and $(\widetilde A,\widetilde b,\widetilde S)$ the upward-sweep (decoder) half, each spanning all grid levels $j=1,\dots,J$, the two together making up one V-cycle; and $(A^*,b^*,S^{*})$ are applied on the finest grid after the upward sweep. In our implementation, the branch substeps carry the constraint, $S=\widetilde S=\partial_v I_\Sigma$, while $S^{*}=\partial_v R$ enforces the regularizer on the output (Appendix~\ref{app.decomposition}).
	
	Only the control $W(\xb,t)\,u+d(t)$ and the nonlinear part $G_{\rm nln}$ are distributed across the V-cycle in \eqref{eq.decom.V}. The linear and constant parts $G_{\rm ln}$ and $G_{\rm const}$ of the model gradient are \emph{not} decomposed: they enter the network once per time step, in the affine step applied on the finest grid after the upward sweep,
	\begin{align}
		&\widetilde U^{\,n+1}=\bar u^{1,L_1} \nonumber\\
		&\hspace{1cm}-\Delta t\Bigl(
		\underbrace{\sum_{s=1}^{c_1} A^{*}_{s}*\bar u^{1,L_1}_{s}+b^{*}}_{\text{control, distributed by }\eqref{eq:full.A1}-\eqref{eq:full.b1}} \nonumber\\
		&\hspace{1cm}+\underbrace{G_{\rm ln}\,\bar u^{1,L_1}+G_{\rm const}}_{\text{once only}}\Bigr).
		\label{eq.postcycle}
	\end{align}
	The asymmetry between the two groups is forced by consistency. Each substep carries one summand of the decomposition, weighted by that substep's own step size $\eta\Delta t$ as in \eqref{eq:full.A1}--\eqref{eq:full.S1}, so the contributions of all substeps add over one time step; the scheme is consistent with \eqref{eq:full_controlled_flow} only if they sum to $W+G_{\rm ln}$ and $d+G_{\rm const}$. Since \eqref{eq:full.A1}--\eqref{eq:full.b1} already exhaust $W$ and $d$, the terms attached for $G_{\rm ln}$ and $G_{\rm const}$ must contribute exactly one copy of each; summing them over $s=1,\dots,c_1$ alongside the control term would overcount them by the factor $c_1$. Consistency fixes that $G_{\rm ln}$ acts once; we use the channel average $\bar u^{1,L_1}$, which is natural because $F$ is a functional of a single image, and any convex combination $\sum_s\omega_s\bar u^{1,L_1}_s$ would serve equally well.
	
	For the choice \eqref{eq:F_Sigma1} one has $\partial_v F(v)=v-f$, hence $G_{\rm ln}=I_{\rm id}$ and $G_{\rm const}=-f$ with the raw observation $f$, and \eqref{eq.postcycle} becomes
	\begin{equation}
		\widetilde U^{\,n+1}=\bar u^{1,L_1}-\Delta t\Bigl(\sum_{s=1}^{c_1} A^{*}_{s}*\bar u^{1,L_1}_{s}+b^{*}+\bigl(\bar u^{1,L_1}-f\bigr)\Bigr).
		\label{eq.postcycle.den}
	\end{equation}
	Note that $f$ here is the observation itself, not the lifted initial value $H(f)$ used to start the flow.

\begin{figure*}[t!]
		\centering
		\includegraphics[width=0.9\textwidth]{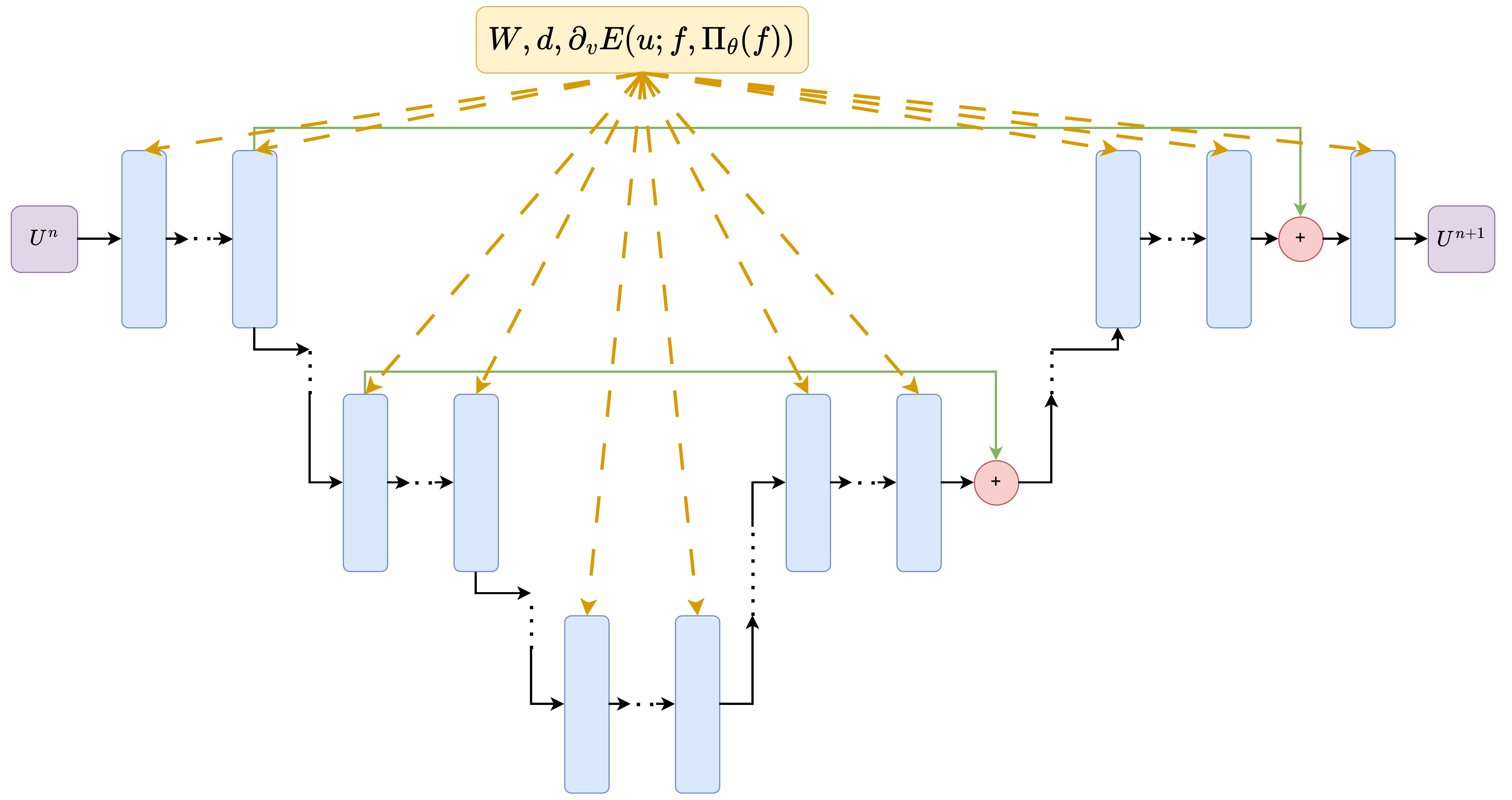}
		\caption{The operator-splitting realization of VNNs on a multigrid V-cycle. The downward (fine-to-coarse) half of the cycle forms the encoder and the upward (coarse-to-fine) half the decoder. The control operators $W,d$ and the nonlinear part $G_{\rm nln}$ of the model gradient are decomposed and distributed across all substeps of both halves; the linear and constant parts $G_{\rm ln}$, $G_{\rm const}$ are not decomposed and act once, in the final affine step on the finest grid. The relaxation step at each grid level acts as a skip connection. From top to bottom, the $j$-th row represents the component of control variables defined over grid level $j$.}
		\label{fig.alg}
	\end{figure*}

	\emph{(iii) Hybrid splitting on each grid.} On grid $\mathcal{T}^j$ the operators assigned there are advanced by $L_j$ sequential substeps, each combining $c_j$ parallel substeps over the subspaces of that level, following the hybrid (sequential--parallel) operator splitting of Appendix~\ref{sec.splitting}. Every substep is one two-step scheme~\eqref{eq.block}, that is, one layer. Collecting these, both halves are indexed by grid level $j$, sequential substep $l$, parallel substep (channel) $k$, and index corresponding to input $s$
	\begin{align}
		W(\xb,t) &= \sum_{j=1}^{J}\sum_{l=1}^{L_j}\sum_{k=1}^{c_j}\sum_{s=1}^{c_{j,l}}A^{j,l}_{k,s}(\xb,t)\nonumber\\
		&+\;\sum_{j=1}^{J}\sum_{l=1}^{L_j}\sum_{k=1}^{c_j}\sum_{s=1}^{\widetilde{c}_{j,l}}\widetilde A^{j,l}_{k,s}(\xb,t)
		\;+\;\sum_{s=1}^{c_1}A^{*}_{s}(\xb,t),\label{eq:full.A1}\\
		d(t) &= \sum_{j,l,k} b^{j,l}_k(\xb,t)\;+\;\sum_{j,l,k}\widetilde b^{j,l}_k(\xb,t)\;+\;b^{*}(\xb,t),\label{eq:full.b1}\\
		G_{\rm nln}(u) &= \sum_{j,l,k}S^{j,l}_k(u)\;+\;\sum_{j,l,k}\widetilde S^{j,l}_k(u)\;+\;S^{*}(u),\label{eq:full.S1}
	\end{align}
	where $c_{j,l}$ ($\widetilde{c}_{j,l}$) is the number of parallel inputs feeding the $(j,l)$-th substep in the encoder (decoder) half. 
	The fully indexed form is given in Appendix~\ref{app.decomposition}. This yields the encoder--decoder--skip structure shown in Figure~\ref{fig.alg}.
	
	The full pseudocode is given in Algorithm~\ref{alg.split} (Appendix~\ref{app.decomposition}). Both the encoder and decoder branches lead to a key subproblem of the same form,
	\begin{equation}
		\frac{u-\bar u}{\eta\Delta t}=\sum_s \widehat{A}_s *\widehat u_s + \widehat b + \widehat S(u),
		\label{eq:subproblem}
	\end{equation}
	where $\eta$ is some constant and $\widehat A_s,\widehat b,\widehat S$ denote its operators generically
	whose nonlinear step is exactly the resolvent in Principle~\ref{prin:activation}.
	
	With this splitting and multigrid decomposition, Algorithm~\ref{alg.split} has the structure of an encoder--decoder network with skip connections: the linear layers correspond to the convolutional control variables and biases $A^{j,l}_{k,s}$, $b^{j,l}_k$ and their decoder counterparts; downsampling and upsampling correspond to grid-level transitions; the coarse-grid correction \eqref{eq.full.cgc} acts as a skip connection; the branch substeps carry the constraint, $S=\widetilde S=\partial_v I_\Sigma$, so their activation is $\chi_\Sigma$ of \eqref{eq:chi_Sigma}; and the regularizer activation $\chi_R^{\Delta t}$ of \eqref{eq:chi_R}, with $S^{*}=\partial_v R$, is applied once per time step in the post-cycle step \eqref{eq.full.final}, which is also where $G_{\rm ln}$ and $G_{\rm const}$ enter. The detailed settings and choice of hyperparameters are presented in Appendix~\ref{sec.hyper}.

	\section{Numerical experiments}
	\label{sec.experiment}
	
	We evaluate the proposed framework with the three regularization strategies introduced in Section~\ref{sec.library} and compare its performance against several state-of-the-art denoising networks.
	
	\subsection{Datasets and comparison models}
	We consider two benchmark datasets: MSRA10K~\cite{cheng2014global}, which contains 10{,}000 color images, and the Extended Complex Scene Saliency Dataset (ECSSD)~\cite{shi2015hierarchical}, which contains 1{,}000 color images. For both datasets, all images are converted to grayscale and resized to $192\times128$. From MSRA10K, we use 800 images for training, 200 images for validation and 200 images for testing. For ECSSD, we use 600 images for training, 200 images for validation and 200 images for testing.
	
	We benchmark the proposed framework against three representative networks:  RDUNet~\cite{gurrola2021residual}, DnCNN~\cite{zhang2017beyond}, and DRUNet~\cite{zhang2021plug}. Performance is assessed using two metrics: (i) the peak signal-to-noise ratio (PSNR); and (ii) the structural similarity index measure (SSIM).
	
	\subsection{Training strategy}
	We adopt the progressive training strategy of~\cite{tai2024pottsmgnet}, in which the network is trained on data with progressively increasing noise levels. Given an ordered list of noise standard deviations $\sigma_1<\sigma_2<\cdots<\sigma_K$, the network is first trained on data with noise level $\sigma_1$ for $N_e$ epochs, after which the noise level is increased to $\sigma_2$ and training continues for another $N_e$ epochs. This procedure is repeated until $N_e$ epochs have been completed at each noise level. Once trained, we get several models corresponding to different noise level. We then evaluated on the test set under the corresponding noise level. In all experiments, we use the standard deviation sequence $\{0,0.3,0.5,0.8,1\}$ and set $N_e=200$. The same training strategy is applied to all models with the learning rate fixed at $10^{-4}$.
	
	\subsection{General performance}
	We first compare the proposed framework with the baseline methods on MSRA10K and ECSSD. In what follows, VNN--TV denotes the proposed framework with a TV regularizer solved by the primal--dual method; VNN--NLTV denotes the proposed framework with a nonlocal TV regularizer using a learnable nonlocal weight $\kappa$ and $a=1$ in (\ref{eq.nltv.neighbor}); and VNN--CT denotes the proposed framework with a cosine-transform regularizer with $8\times 8$ patches. The results are presented in Tables~\ref{tab.masra10k} and~\ref{tab.ecssd}. Overall, RDUNet works better with low to mid noise levels (0.3 and 0.5); and VNN--TV, VNN--NLTV, VNN--CT exhibit better performance with mid to high noise levels (0.5, 0.8, 1), achieving higher PSNR and SSIM.

\begin{figure*}[t!]
		\centering
		\begin{tabular}{cccc}
			& SD=0.5 & SD=0.8 & SD=1.0\\
			Clean & \includegraphics[align=c,width=0.22\textwidth]{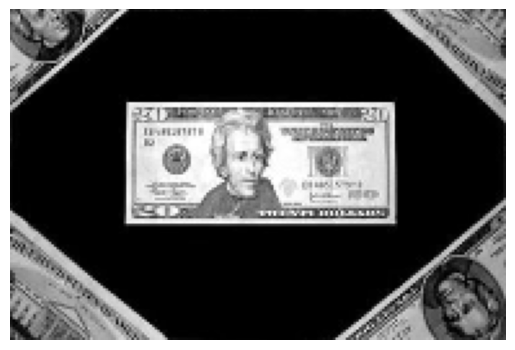} &
			\includegraphics[align=c,width=0.22\textwidth]{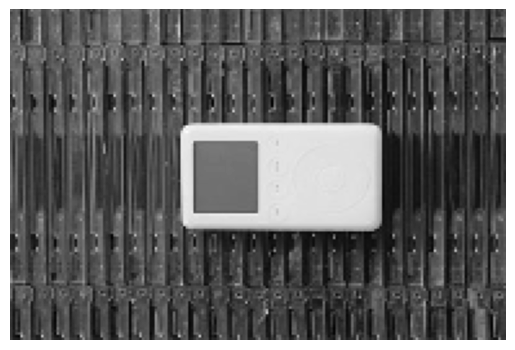} &
			\includegraphics[align=c,width=0.22\textwidth]{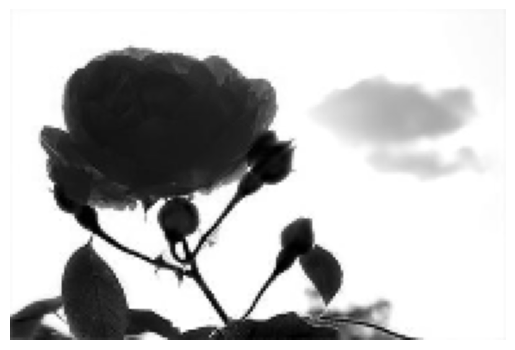}\\
			Noisy & \includegraphics[align=c,width=0.22\textwidth]{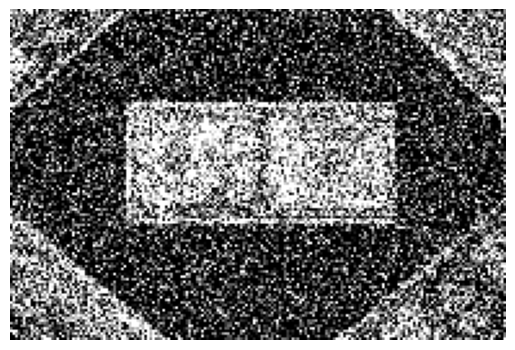} &
			\includegraphics[align=c,width=0.22\textwidth]{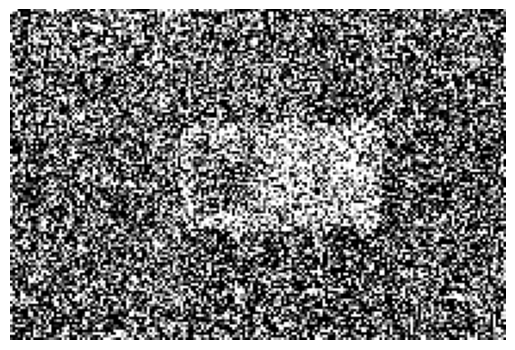} &
			\includegraphics[align=c,width=0.22\textwidth]{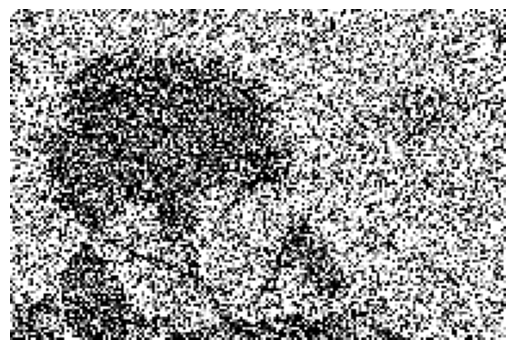}\\
			VNN--TV & \includegraphics[align=c,width=0.22\textwidth]{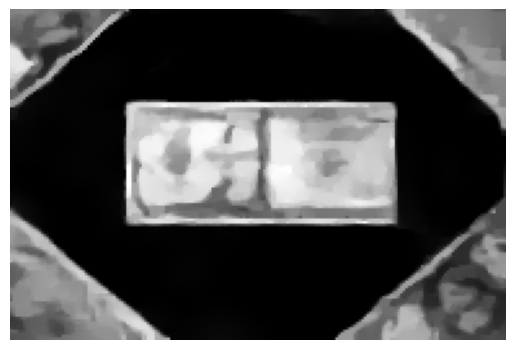} &
			\includegraphics[align=c,width=0.22\textwidth]{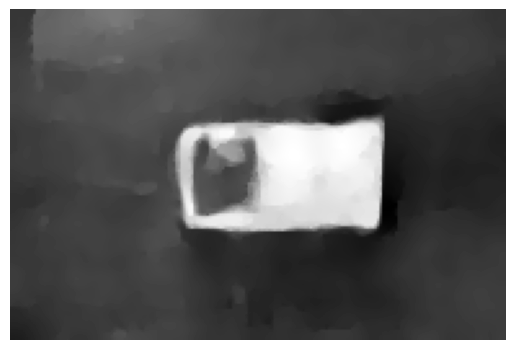} &
			\includegraphics[align=c,width=0.22\textwidth]{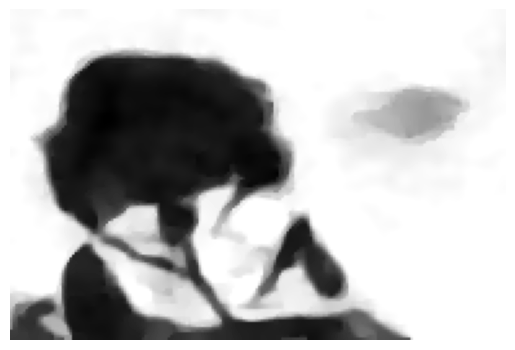}\\
			VNN--NLTV & \includegraphics[align=c,width=0.22\textwidth]{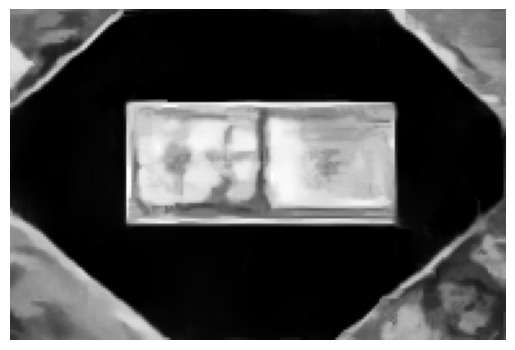} &
			\includegraphics[align=c,width=0.22\textwidth]{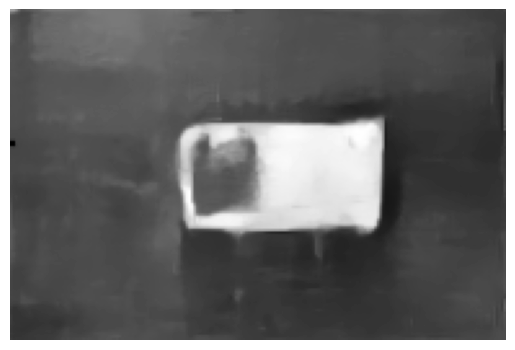} &
			\includegraphics[align=c,width=0.22\textwidth]{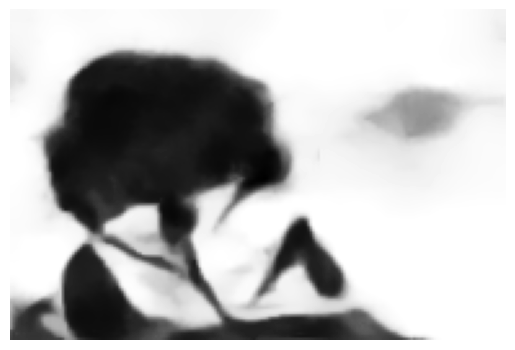}\\
			VNN--CT & \includegraphics[align=c,width=0.22\textwidth]{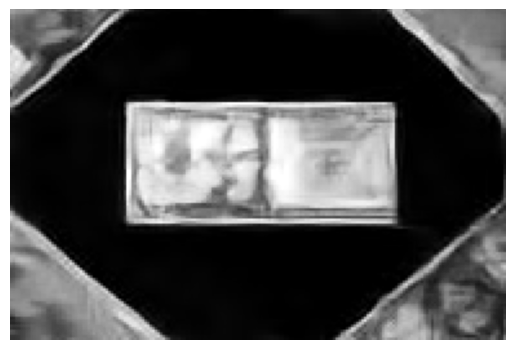} &
			\includegraphics[align=c,width=0.22\textwidth]{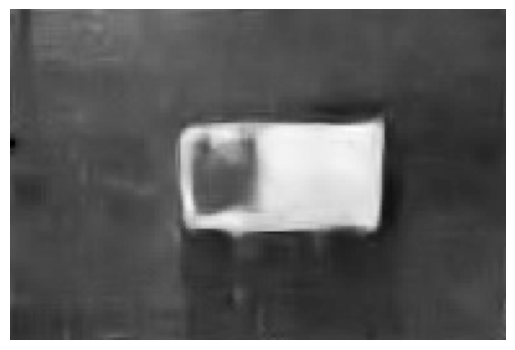} &
			\includegraphics[align=c,width=0.22\textwidth]{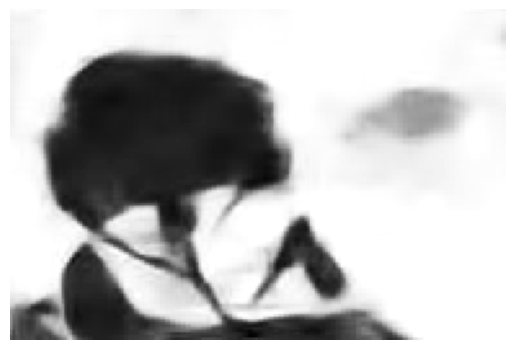}\\
			RDUNet & \includegraphics[align=c,width=0.22\textwidth]{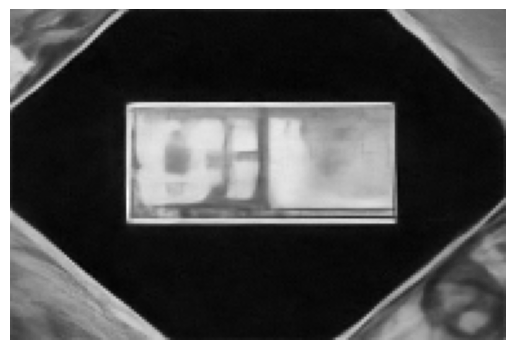} &
			\includegraphics[align=c,width=0.22\textwidth]{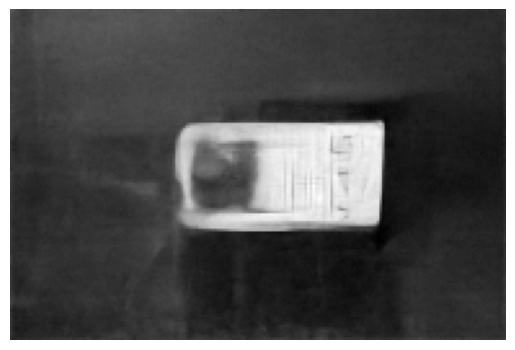} &
			\includegraphics[align=c,width=0.22\textwidth]{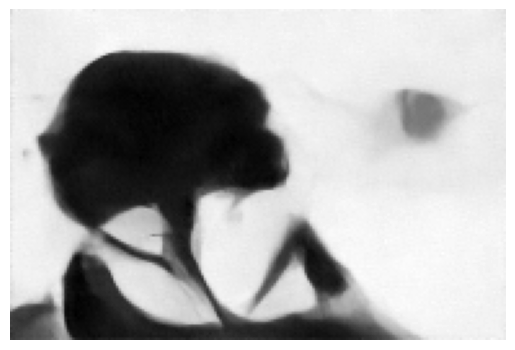}\\
			DnCNN & \includegraphics[align=c,width=0.22\textwidth]{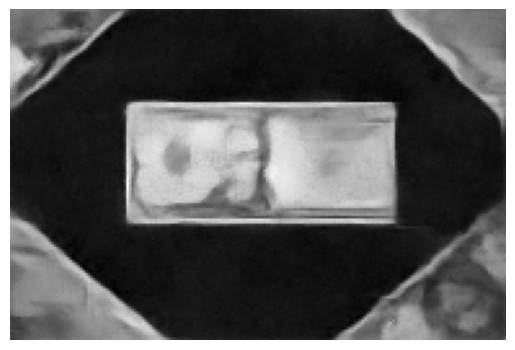} &
			\includegraphics[align=c,width=0.22\textwidth]{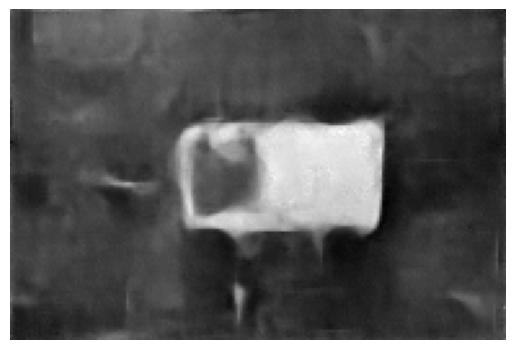} &
			\includegraphics[align=c,width=0.22\textwidth]{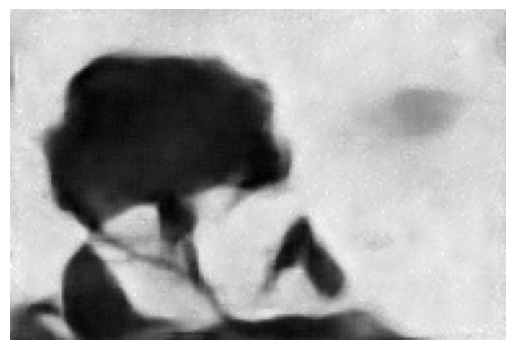}\\
			DRUNet & \includegraphics[align=c,width=0.22\textwidth]{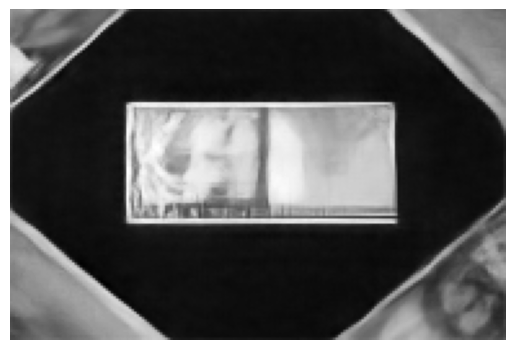} &
			\includegraphics[align=c,width=0.22\textwidth]{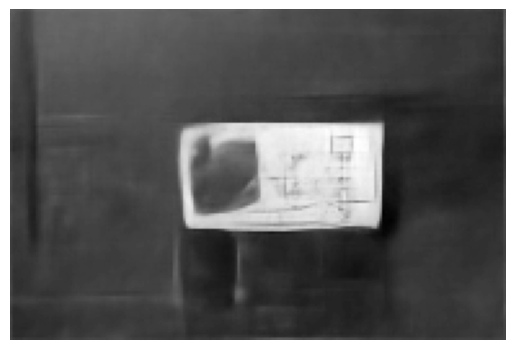} &
			\includegraphics[align=c,width=0.22\textwidth]{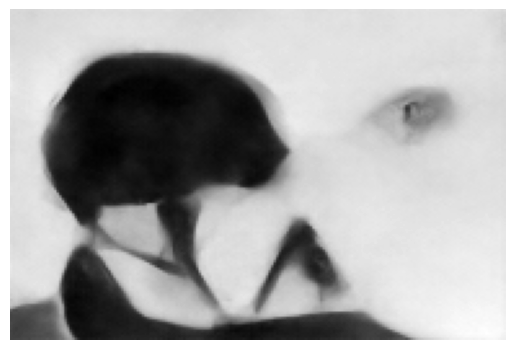}
		\end{tabular}
		\caption{(General performance.) Denoised images produced by the proposed framework and the baseline models on MSRA10K.}
		\label{fig.masra10k.img}
	\end{figure*}

\begin{figure*}[t!]
		\centering
		\begin{tabular}{cccc}
			& SD=0.5 & SD=0.8 & SD=1.0\\
			Clean & \includegraphics[align=c,width=0.22\textwidth]{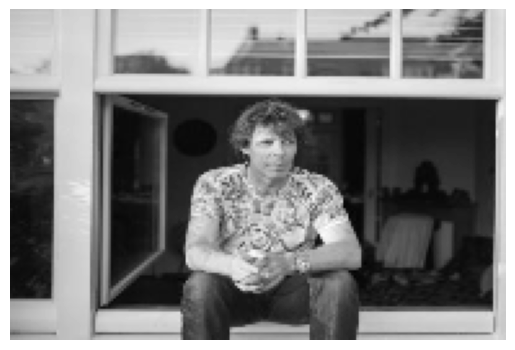} &
			\includegraphics[align=c,width=0.22\textwidth]{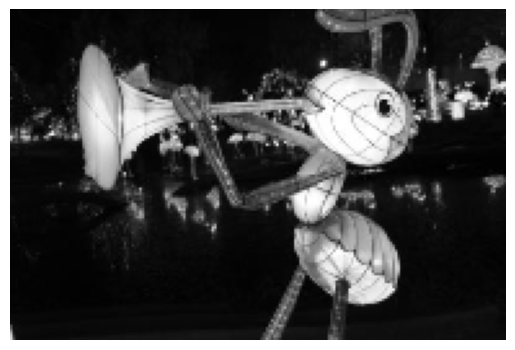} &
			\includegraphics[align=c,width=0.22\textwidth]{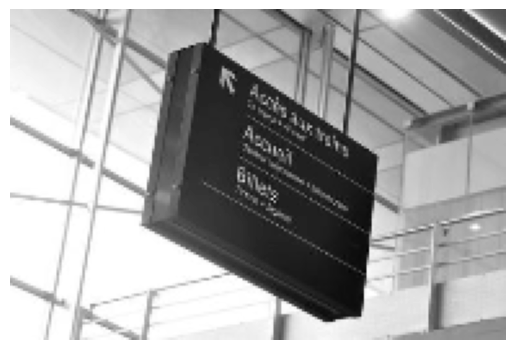}\\
			Noisy & \includegraphics[align=c,width=0.22\textwidth]{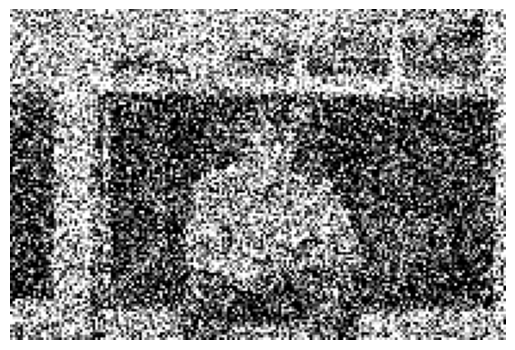} &
			\includegraphics[align=c,width=0.22\textwidth]{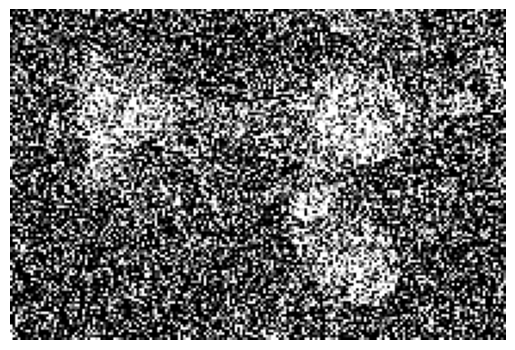} &
			\includegraphics[align=c,width=0.22\textwidth]{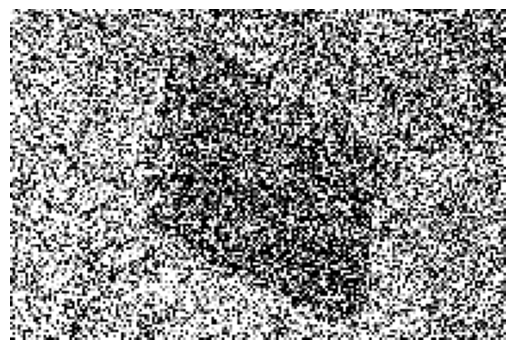}\\
			VNN--TV & \includegraphics[align=c,width=0.22\textwidth]{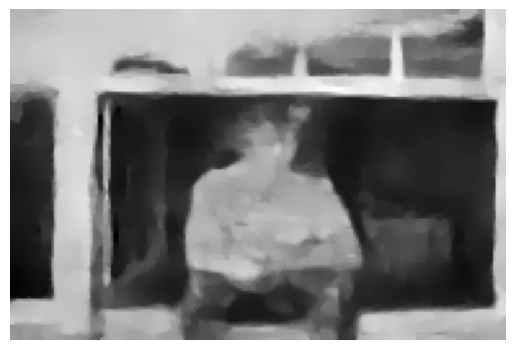} &
			\includegraphics[align=c,width=0.22\textwidth]{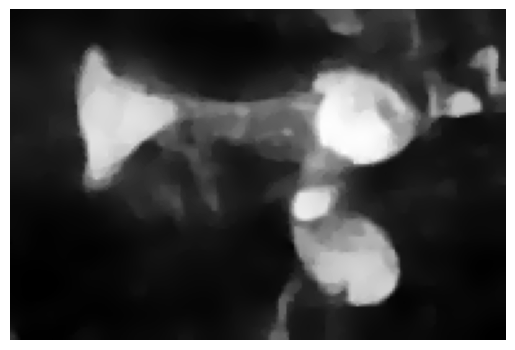} &
			\includegraphics[align=c,width=0.22\textwidth]{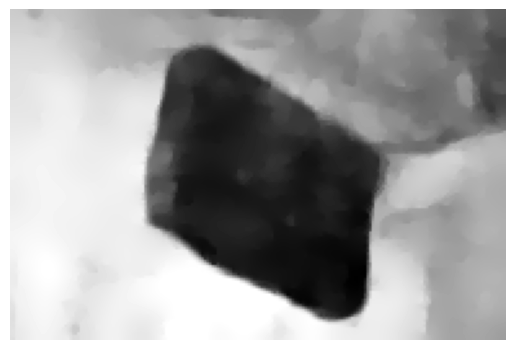}\\
			VNN--NLTV & \includegraphics[align=c,width=0.22\textwidth]{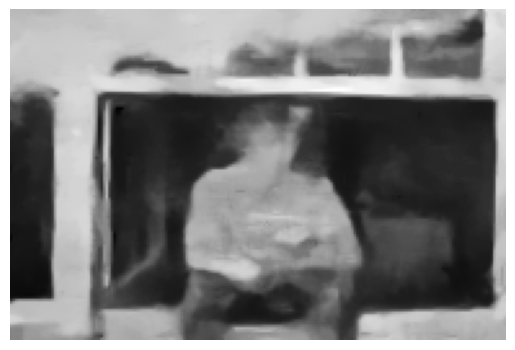} &
			\includegraphics[align=c,width=0.22\textwidth]{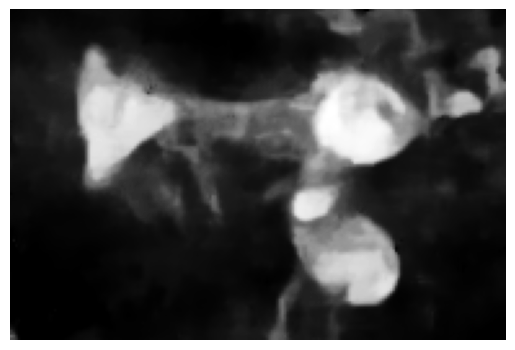} &
			\includegraphics[align=c,width=0.22\textwidth]{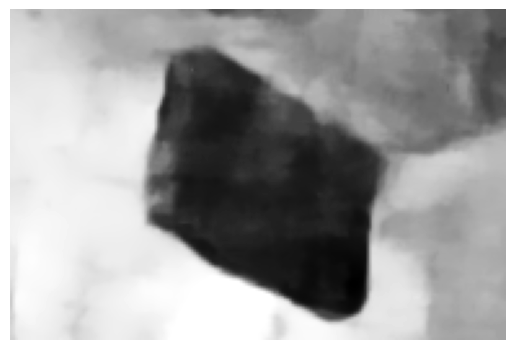}\\
			VNN--CT & \includegraphics[align=c,width=0.22\textwidth]{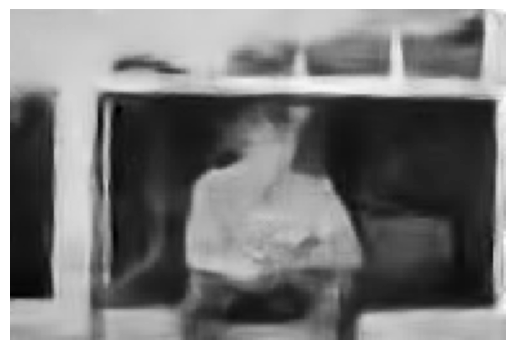} &
			\includegraphics[align=c,width=0.22\textwidth]{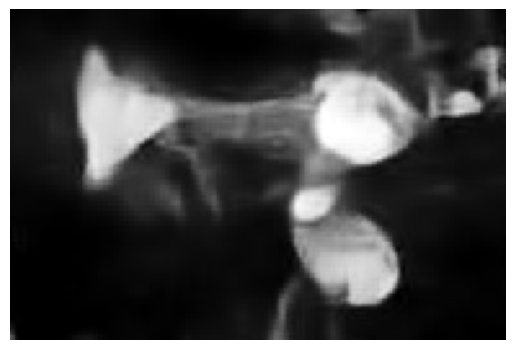} &
			\includegraphics[align=c,width=0.22\textwidth]{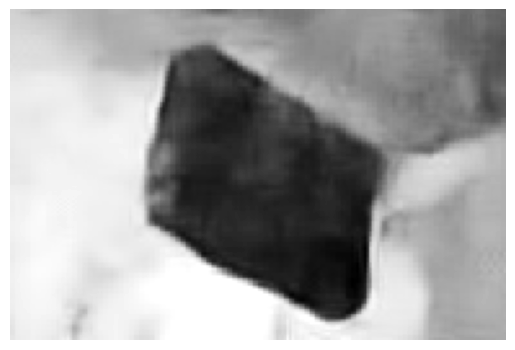}\\
			RDUNet & \includegraphics[align=c,width=0.22\textwidth]{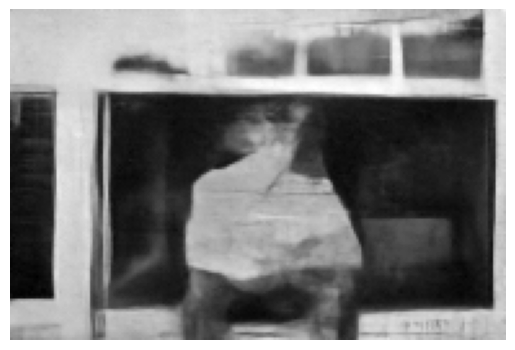} &
			\includegraphics[align=c,width=0.22\textwidth]{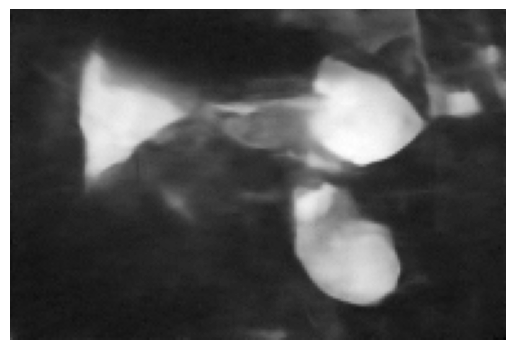} &
			\includegraphics[align=c,width=0.22\textwidth]{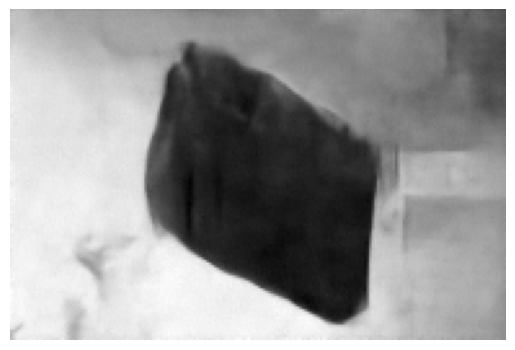}\\
			DnCNN & \includegraphics[align=c,width=0.22\textwidth]{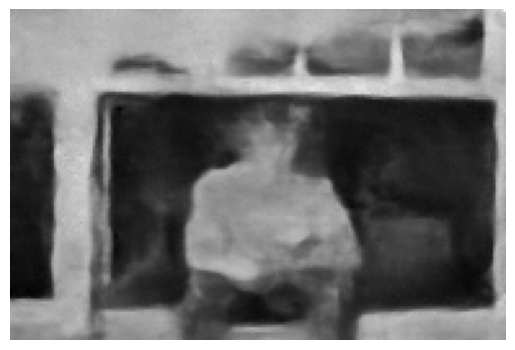} &
			\includegraphics[align=c,width=0.22\textwidth]{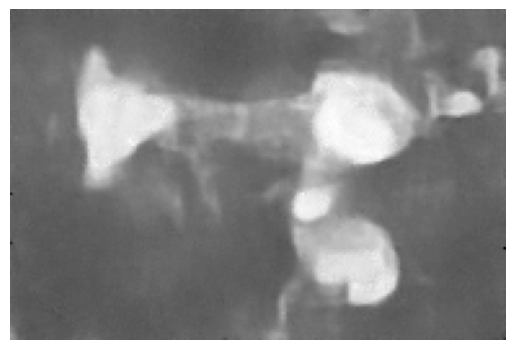} &
			\includegraphics[align=c,width=0.22\textwidth]{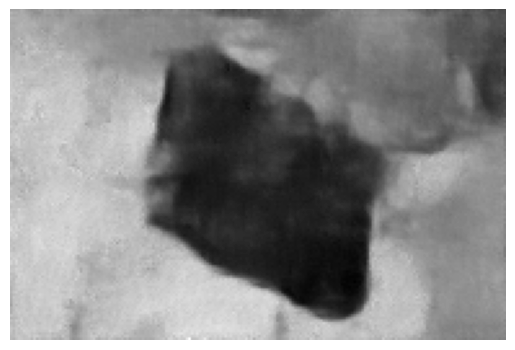}\\
			DRUNet & \includegraphics[align=c,width=0.22\textwidth]{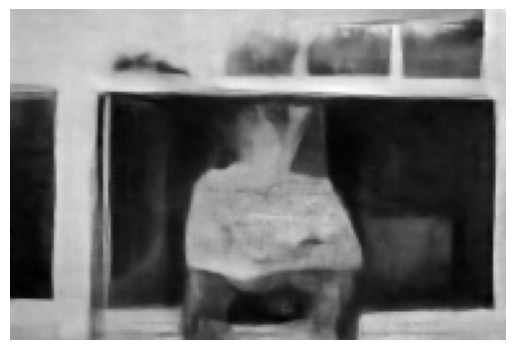} &
			\includegraphics[align=c,width=0.22\textwidth]{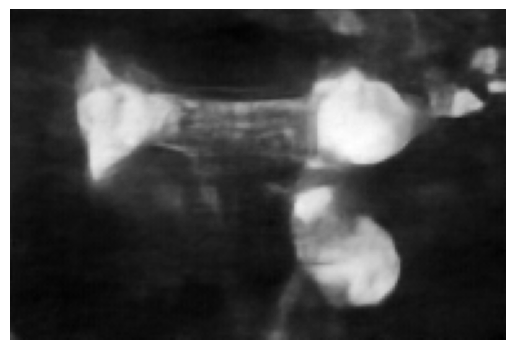} &
			\includegraphics[align=c,width=0.22\textwidth]{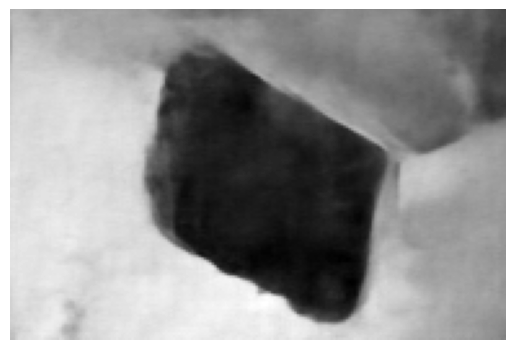}
		\end{tabular}
		\caption{(General performance.) Denoised images produced by the proposed framework and the baseline models on ECSSD.}
		\label{fig.ecssd.img}
	\end{figure*}

	Qualitative comparisons are presented in Figures~\ref{fig.masra10k.img} and~\ref{fig.ecssd.img}. Overall, VNNs yield the most visually favorable reconstructions.
	On MSRA10K (Figure~\ref{fig.masra10k.img}), VNNs best recover the head in the cash image, achieve the strongest contrast in the flower image, and provide the cleanest reconstruction in the remote image. In contrast, the outputs of RDUNet, DnCNN, and DRUNet are either visibly noisy or oversmoothed. In particular, for the remote image, these methods introduce noticeable hallucinations in either the remote itself or the background.
	Similar trends are observed on ECSSD (Figure~\ref{fig.ecssd.img}). VNNs provide the best recovery of the man’s head in the first image, the cleanest reconstruction of the ant in the second image, and the smoothest boundary of the sign in the third image. The competing methods again tend to retain noise, oversmooth fine structures, or introduce artifacts.
	
	\begin{table*}[t!]
		\centering
		\caption{(General performance.) PSNR and SSIM on MSRA10K. The best value at each noise level is shown in bold.}
		\begin{tabular}{c|c|c|c|c|c|c}
			\multicolumn{7}{c}{(a) PSNR}\\
			\hline
			SD & VNN-TV & VNN-NLTV & VNN-CT & DRUNet & RDUNet & DnCNN\\
			\hline
			0.3 & 24.36 & 24.39 & 24.45 & 24.76 & {\bf 24.81} & 24.12\\
			\hline
			0.5 & 22.59 & 22.65 & 22.67 & 22.76 & {\bf 22.84} & 22.30\\
			\hline
			0.8 & 21.04 & 21.08 & {\bf 21.10} & 20.97 & 20.75 & 20.61\\
			\hline
			1.0 & 20.32 & {\bf 20.43} & 20.40 & 20.12 & 19.86 & 19.94\\
			\hline
		\end{tabular}
		
		\vspace{0.2cm}

		\begin{tabular}{c|c|c|c|c|c|c}
			\multicolumn{7}{c}{(b) SSIM}\\
			\hline
			SD & VNN-TV & VNN-NLTV & VNN-CT & DRUNet & RDUNet & DnCNN\\
			\hline
			0.3 & 0.6689 & 0.6728 & 0.6740 & 0.6848 & {\bf 0.6870} & 0.6347\\
			\hline
			0.5 & 0.6006 & {\bf 0.6037} & 0.5997 & 0.6027 & 0.6023 & 0.5563\\
			\hline
			0.8 & 0.5337 & {\bf 0.5379} & 0.5365 & 0.5291 & 0.5132 & 0.4805\\
			\hline
			1.0 & 0.5011 & {\bf 0.5175} & 0.5078 & 0.4929 & 0.4780 & 0.4461\\
			\hline
		\end{tabular}
		\label{tab.masra10k}
	\end{table*}

	\begin{table*}[t!]
		\centering
		\caption{(General performance.) PSNR and SSIM on ECSSD. The best value at each noise level is shown in bold. }
		\begin{tabular}{c|c|c|c|c|c|c}
			\multicolumn{7}{c}{(a) PSNR}\\
			\hline
			SD & VNN-TV & VNN-NLTV & VNN-CT & DRUNet & RDUNet & DnCNN\\
			\hline
			0.3 & 22.40 & 22.37 & 22.43 & 22.63 & {\bf 22.68} & 22.25\\
			\hline
			0.5 & 20.72 & 20.72 & 20.73 & 20.78 & {\bf 20.82} & 20.53\\
			\hline
			0.8 & 19.30 & 19.30 & {\bf 19.31} & 19.16 & 18.88 & 19.05\\
			\hline
			1.0 & 18.68 & {\bf 18.70} & 18.70 & 18.36 & 18.12 & 18.47\\
			\hline
		\end{tabular}

		\vspace{0.2cm}

		\begin{tabular}{c|c|c|c|c|c|c}
			\multicolumn{7}{c}{(b) SSIM}\\
			\hline
			SD & VNN-TV & VNN-NLTV & VNN-CT & DRUNet & RDUNet & DnCNN\\
			\hline
			0.3 & 0.6015 & 0.5969 & 0.6046 & 0.6133 & {\bf 0.6176} & 0.5789\\
			\hline
			0.5 & 0.5006 & 0.5019 & 0.5011 & 0.5037 & {\bf 0.5062} & 0.4765\\
			\hline
			0.8 & {\bf 0.4222} & 0.4204 & 0.4219 & 0.4068 & 0.3876 & 0.3889\\
			\hline
			1.0 & 0.3876 & {\bf 0.3901} & 0.3885 & 0.3623 & 0.3485 & 0.3570\\
			\hline
		\end{tabular}

		\label{tab.ecssd}
	\end{table*}
	
	\subsection{Ablation: TV regularizer}
	For the TV regularizer, we compare the two implementations of VNN--TV described in Section~\ref{sec.J.tv}: the primal--dual variant and the operator-splitting variant. The results are reported in Table~\ref{tab:tv}. The primal--dual variant outperforms the operator-splitting variant consistently for most noise levels.
	
	A plausible explanation is twofold. First, the primal--dual variant updates the primal and dual variables through fully explicit formulas, which yields a more stable optimization procedure. Second, the operator-splitting variant requires solving~\eqref{eq.os.u}, which we implement in the Fourier domain for efficiency. In~\eqref{eq.os.fft}, however, only the real part of the inverse Fourier transform is retained while the imaginary part is discarded. This approximation may both lose image information and impair gradient propagation during backpropagation, resulting in inferior performance.
	
	\begin{table*}[t!]
		\centering
		\caption{(TV regularizer.) Performance comparison of VNN--TV with the primal--dual solver and the operator-splitting solver.}
		\begin{tabular}{c|c|c}
			\multicolumn{3}{c}{(a) PSNR}\\
			\hline
			SD & Primal Dual & Operator Splitting\\
			\hline
			0.3 & {\bf 24.36} & 24.26\\
			\hline
			0.5 & {\bf 22.59} & 22.52\\
			\hline
			0.8 & {\bf 21.04} & 20.99\\
			\hline
			1.0 & 20.32 & {\bf 20.34}\\
			\hline
		\end{tabular}
		
		\vspace{0.2cm}
		
		\begin{tabular}{c|c|c}
			\multicolumn{3}{c}{(b) SSIM}\\
			\hline
			SD & Primal Dual & Operator Splitting\\
			\hline
			0.3 & {\bf 0.6689} & 0.6648\\
			\hline
			0.5 & {\bf 0.6006} & 0.5909\\
			\hline
			0.8 & {\bf 0.5337} & 0.5280\\
			\hline
			1.0 & 0.5011 & {\bf 0.5021}\\
			\hline
		\end{tabular}
		
		\label{tab:tv}
	\end{table*}

	\subsection{Ablation: nonlocal TV regularizer}
	For the nonlocal TV regularizer, we study the influence of the parameter $a$ in~(\ref{eq.nltv.neighbor}) and choices of the nonlocal weight $\kappa$, i.e., either fixed or learnable. The results are shown in Table~\ref{tab:nltv}. In general, results with learnable $\kappa$ outperforms those with fixed $\kappa$. This is reasonable as the learned $\kappa$ is data-adaptive. Results with $a=2$ gives higher PSNR while results with $a=1$ gives better SSIM.
	
	\begin{table*}[t!]
		\centering
		\caption{(Nonlocal TV regularizer.) Performance comparison of VNN--NLTV with $a=1,2$ in~(\ref{eq.nltv.neighbor}) and fixed or learnable nonlocal weight $\kappa$. For fixed $\kappa$, (\ref{eq.nltv.kappa.dis}) is used.}
		\begin{tabular}{c|c|c|c|c}
			\multicolumn{5}{c}{(a) PSNR}\\
			\hline
			SD & $a=1$, fixed $\kappa$ & $a=1$, learnable $\kappa$ & $a=2$, fixed $\kappa$ & $a=2$, learnable $\kappa$\\
			\hline
			0.3 & 24.40 & 24.39 & 24.33 & {\bf 24.43}\\
			\hline
			0.5 & 22.62 & 22.65 & 22.61 & {\bf 22.66}\\
			\hline
			0.8 & {\bf 21.08} & {\bf 21.08} & 21.07 & 21.06\\
			\hline
			1.0 & 20.39 & 20.43 & 20.40 & {\bf 20.46}\\
			\hline
		\end{tabular}
		
		\vspace{0.2cm}

		\begin{tabular}{c|c|c|c|c}
			\multicolumn{5}{c}{(b) SSIM}\\
			\hline
			SD & $a=1$, fixed $\kappa$ & $a=1$, learnable $\kappa$ & $a=2$, fixed $\kappa$ & $a=2$, learnable $\kappa$\\
			\hline
			0.3 & {\bf 0.6749} & 0.6728 & 0.6709 & 0.6747\\
			\hline
			0.5 & 0.6016 & {\bf 0.6037} & 0.5988 & 0.6022\\
			\hline
			0.8 & {\bf 0.5425} & 0.5379 & 0.5376 & 0.5389\\
			\hline
			1.0 & 0.5122 & {\bf 0.5175} & 0.5097 & 0.5138\\
			\hline
		\end{tabular}

		\label{tab:nltv}
	\end{table*}

	\subsection{Ablation: cosine-transform regularizer}
	For the cosine-transform regularizer, we examine the effect of the patch size on the performance of VNN--CT. The results are shown in Table~\ref{tab:ct}. The performance is not sensitive to the patch size. Nevertheless, the configurations using $8\times8$ patch consistently yield slightly better results than the configuration using other patch size.
	
	\begin{table*}[t!]
		\centering
		\caption{(Cosine-transform regularizer.) Performance comparison of VNN--CT with $8\times8$, $16\times16$, and $32\times32$ patches.}
		\begin{tabular}{c|c|c|c}
			\multicolumn{4}{c}{(a) PSNR}\\
			\hline
			SD & $8\times8$ patch & $16\times16$ patch & $32\times32$ patch\\
			\hline
			0.3 & {\bf 24.45} & 24.41 & 24.37\\
			\hline
			0.5 & {\bf 22.67} & 22.66 & 22.62\\
			\hline
			0.8 & 21.10 & {\bf 21.11} & 21.06\\
			\hline
			1.0 & {\bf 20.40} & 20.40 & 20.38\\
			\hline
		\end{tabular}
		
		\vspace{0.2cm}
		
		\begin{tabular}{c|c|c|c}
			\multicolumn{4}{c}{(b) SSIM}\\
			\hline
			SD & $8\times8$ patch & $16\times16$ patch & $32\times32$ patch\\
			\hline
			0.3 & {\bf 0.6740} & 0.6662 & 0.6656\\
			\hline
			0.5 & {\bf 0.5997} & 0.5979 & 0.5952\\
			\hline
			0.8 & {\bf 0.5365} & 0.5337 & 0.5331\\
			\hline
			1.0 & 0.5078 & 0.5105 & {\bf 0.5107}\\
			\hline
		\end{tabular}
		\label{tab:ct}
	\end{table*}

	\section{Conclusion}
	\label{sec.conclusion}
	In this work, we proposed VNNs (Variational Neural Networks), a general and principled framework that systematically turns variational models into deep neural network architectures. Starting from a variational formulation comprising a fidelity term, a nonlinear regularizer, and a feasibility constraint, we derived a gradient-flow-style optimal control problem with three increasingly general levels of learnable structure: linear control variables, data-adaptive regularizer parameters, and their combination. We also developed an operator-splitting algorithm based on hybrid multigrid splitting to solve it. A central theoretical contribution is the \emph{regularizer-induced activation principle} (Principle~\ref{prin:activation}): once the controlled gradient flow is time-discretized, the activation function in each resulting layer is not a free design choice but is fully determined by the pair $(R,\Sigma)$, while the linear layers encode the controls together with any linear component of the model gradient. This establishes an explicit and interpretable correspondence between variational models and network design, and unifies a number of existing interpretable architectures, including CNNs/UNets, PottsMGNet, and Double-well Net, as special instances of the framework, while also distinguishing VNNs clearly from algorithm unrolling and plug-and-play methods.
	
	To demonstrate the flexibility of the framework, we instantiated VNNs for image denoising under three concrete regularization schemes, namely total variation (VNN--TV), nonlocal total variation (VNN--NLTV), and cosine-transform-based regularization (VNN--CT), each yielding a distinct but mathematically interpretable architecture in which the activation is itself a small, structured optimization subroutine. Systematic numerical experiments on the MSRA10K and ECSSD datasets show that VNNs are competitive with, and in several cases outperform, representative state-of-the-art denoising networks such as DnCNN, RDUNet, and DRUNet, both quantitatively (in terms of test loss, PSNR, and SSIM) and visually.
	Beyond image denoising, the VNNs framework is broadly applicable to any problem admitting a variational or optimal control formulation. 
	
	\begin{algorithm*}[!ht]
		\caption{A mixed operator-splitting scheme for (\ref{eq:full_controlled_flow})}\label{alg.split}
		\footnotesize
		\setlength{\abovedisplayskip}{3pt}\setlength{\belowdisplayskip}{3pt}
		\setlength{\abovedisplayshortskip}{3pt}\setlength{\belowdisplayshortskip}{3pt}
		\begin{algorithmic}
			\STATE {\bf Data:} the solution $U^n$ at time $t^n$.
			\STATE {\bf Result:} the computed solution $U^{n+1}$ at time $t^{n+1}$.
			\STATE {\bf Set} $c_{0}=1$, $L_0=1$, $v^{0}=U^n$, $v_1^{0,1}=U^n$.
			\STATE \textit{Downward sweep (encoder).}
			\FOR {$j=1,\cdots,J$}
			\STATE Set $v^{j,0}=\cR(v^{j-1,L_{j-1}})$ and $v_k^{j,0}=\cR(v_k^{j-1,L_{j-1}})$, $k=1,\dots,c_{j-1}$.
			\FOR {$l=1,\dots,L_{j}$}
			\FOR {$k=1,\dots,c_{j}$}
			\STATE Compute $v_k^{j,l}$ by solving
			\begin{equation}
				\frac {v_k^{j,l} - v^{j,l-1}} {c_j \Delta t } =
				\sum_{s=1}^{c_{j,l}} A_{k,s}^{j,l}(t^n) * v_s^{j,l-1} + b_{k}^{j,l}(t^n) + S_{k}^{j,l}(v_k^{j,l}).
				\label{eq.full.v}
			\end{equation}
			\ENDFOR
			\STATE Set $\displaystyle v^{j,l}=\frac 1 {c_{j}}\sum_{k=1}^{c_{j}} v_k^{j,l}$.
			\ENDFOR
			\ENDFOR
			\STATE {\bf Set} $\bar{u}^{J,L_J}=v^{J,L_J}$ and $u_k^{J,L_J}=v_k^{J,L_J}$, $k=1,\dots,c_J$.
			\STATE \textit{Upward sweep (decoder).}
			\FOR {$j=J-1,\cdots,1$}
			\STATE Set the level-$j$ entry state as the fine state plus the prolongated \emph{correction} accumulated on the coarser grids,
			\begin{equation}
				u^{j,0}_k = v^{j,L_j}_k+\omega_j\,\cU\Bigl(\bigl\langle\bar{u}^{\,j+1,L_{j+1}}\bigr\rangle-\bigl\langle v^{\,j+1,0}\bigr\rangle\Bigr),
				\qquad u^{j,0}=\frac{1}{c_j}\sum_{k=1}^{c_j}u^{j,0}_k,
				\label{eq.full.cgc}
			\end{equation}
			\STATE for $k=1,\dots,c_j$, where $v^{j+1,0}=\cR(v^{j,L_j})$ is the restricted state formed on the way down, before the level-$(j+1)$ substeps act, and $\langle\cdot\rangle$ denotes the average over the parallel components.
			\FOR {$l=1,\dots,L_j$}
			\FOR {$k=1,\dots,c_j$}
			\STATE Compute $u_k^{j,l}$ by solving
			\begin{equation}
				\frac {u_k^{j,l} - u^{j,l-1}} { c_{j} \Delta t } =
				\sum_{s=1}^{\tilde{c}_{j,l}} \tilde A_{k,s}^{j,l}(t^n) * u_s^{j,l-1} + \tilde b_{k}^{j,l}(t^n) + \tilde S_{k}^{j,l}(u_k^{j,l}).
				\label{eq.full.u}
			\end{equation}
			\ENDFOR
			\STATE Set $\displaystyle u^{j,l}=\frac 1 {c_{j}}\sum_{k=1}^{c_j} u_k^{j,l}$.
			\ENDFOR
			\STATE Set $\bar{u}^{j,L_j}_k=u^{j,L_j}_k$ and $\bar{u}^{j,L_j}=\frac{1}{c_j}\sum_{k=1}^{c_j}\bar{u}_k^{j,L_j}$; the skip connection is already carried by \eqref{eq.full.cgc}.
			\ENDFOR
			\STATE \textit{Output: one affine step on the finest grid, then the two activations.}
			\STATE Compute the output as
			\begin{align}
				\widetilde{U}^{n+1}&=\bar{u}^{1,L_1}-\Delta t\Bigl(\sum_{s=1}^{c_1}A^{*}_{s}*\bar{u}^{1,L_1}_{s}+b^{*}+G_{\rm ln}\,\bar{u}^{1,L_1}+G_{\rm const}\Bigr),\\
				U^{n+1}&=\chi_\Sigma\bigl(\chi_R^{\Delta t}(\widetilde{U}^{n+1})\bigr),
				\label{eq.full.final}
			\end{align}
			\STATE with $\chi_R^{\Delta t}$ and $\chi_\Sigma$ as in \eqref{eq:chi_R}--\eqref{eq:chi_Sigma}.
		\end{algorithmic}
	\end{algorithm*}

	\appendix
	\section*{Appendix}

	\section{Hybrid operator-splitting method}
	\label{sec.splitting}
	Section \ref{sec.control} is a standard example of sequential splitting \cite[Section 2.2]{glowinski2017some}, which splits and solves the operators in the initial value problem sequentially. Another strategy for splitting is the parallel splitting \cite{lu1992parallel}, which splits and solves the operators in the initial value problem in parallel. The hybrid splitting introduced in \cite{tai2024pottsmgnet} is a combination of sequential and parallel splitting.
	
	Consider solving an initial value problem in the form of 
	\begin{align}
		\begin{cases}
			u_t+\sum_{k=1}^K \sum_{s=1}^S A_{k,s}(t,u)=0 \mbox{ in } \Omega\times (0,T],\\
			u(0)=u_0,
		\end{cases}
		\label{eq.app.ivp}
	\end{align}
	where $\Omega$ is the physical computational domain, and $T>0$ is the terminating time.
	Denote the discretized time as $t^n=n\Delta t$ and the numerical solution at $t^n$ by $u^n$. Given $u^n$, the hybrid splitting computes $u^{n+1}$ by sequentially computing 
	$$u^n\rightarrow u^{n+1/K} \rightarrow \cdots \rightarrow u^{n+1}.$$
	When we compute $u^{n+k/K}$, operators $\{A_{k,s}\}_{s=1}^S$ are used as follows:
	
	For $s=1,...,S$, compute $u^{n+k/K,s}$ via solving
	\begin{align}
		\begin{cases}
			u_t+SA_{k,s}(t,u)=0 \mbox{ in } \Omega\times (t^n,t^{n+1}],\\
			u(t^n)=u^n
		\end{cases}
	\end{align}
	and set $u^{n+k/K,s}=u(t^{n+1})$. Then compute
	\begin{align}
		u^{n+k/K}=\frac{1}{S}\sum_{s=1}^S u^{n+k/K,s}.
	\end{align}
	Under certain conditions, it has been shown in \cite[Theorem D.1]{tai2024pottsmgnet} that the hybrid splitting method is $O(\Delta t)$ accurate for solving (\ref{eq.app.ivp}).

	\section{The multigrid V-cycle}
	\label{app.multigrid}
	Following standard practice~\cite{chan1994domain,tai2002global,xu1992iterative}, fix a sequence of grids $\{\mathcal{T}^j\}_{j=1}^J$ over the image domain $\Omega$, with $\mathcal{T}^1$ the finest and $\mathcal{T}^J$ the coarsest. On a uniform mesh of size $m\times n$ with $m=2^{s_1}$, $n=2^{s_2}$, grid $\mathcal{T}^j$ has $m_j\times n_j$ patches with
	\begin{equation}
		m_j = 2^{s_1-j+1},\qquad n_j = 2^{s_2-j+1},\qquad h_j = 2^{j-1}h,
		\label{eq.mg.sizes}
	\end{equation}
	where $h$ is the spacing on $\mathcal{T}^1$. Functions on $\mathcal{T}^j$ are represented in the piecewise-constant basis $\mathcal{V}^j=\{\phi^j_{p,q}\}_{p,q}$, where $\phi^j_{p,q}$ is the indicator of the patch with index $(p,q)$. Information is transferred between adjacent grids by a downsampling (restriction) operator
	\[
	\mathcal{R}(\cdot):\;\mathcal{T}^j\longrightarrow \mathcal{T}^{j+1},
	\]
	which transforms each $2\times 2$ patch of $\mathcal{T}^j$ to produce one patch on $\mathcal{T}^{j+1}$ (such as averaging); and an upsampling (prolongation) operator
	\[
	\mathcal{U}(\cdot):\;\mathcal{T}^{j+1}\longrightarrow \mathcal{T}^j,
	\]
	which transforms each patch on $\mathcal{T}^{j+1}$ to the four corresponding patches on $\mathcal{T}^j$ (such as interpolation).
	
\begin{figure}[t!]
		\centering
		\includegraphics[width=0.9\linewidth]{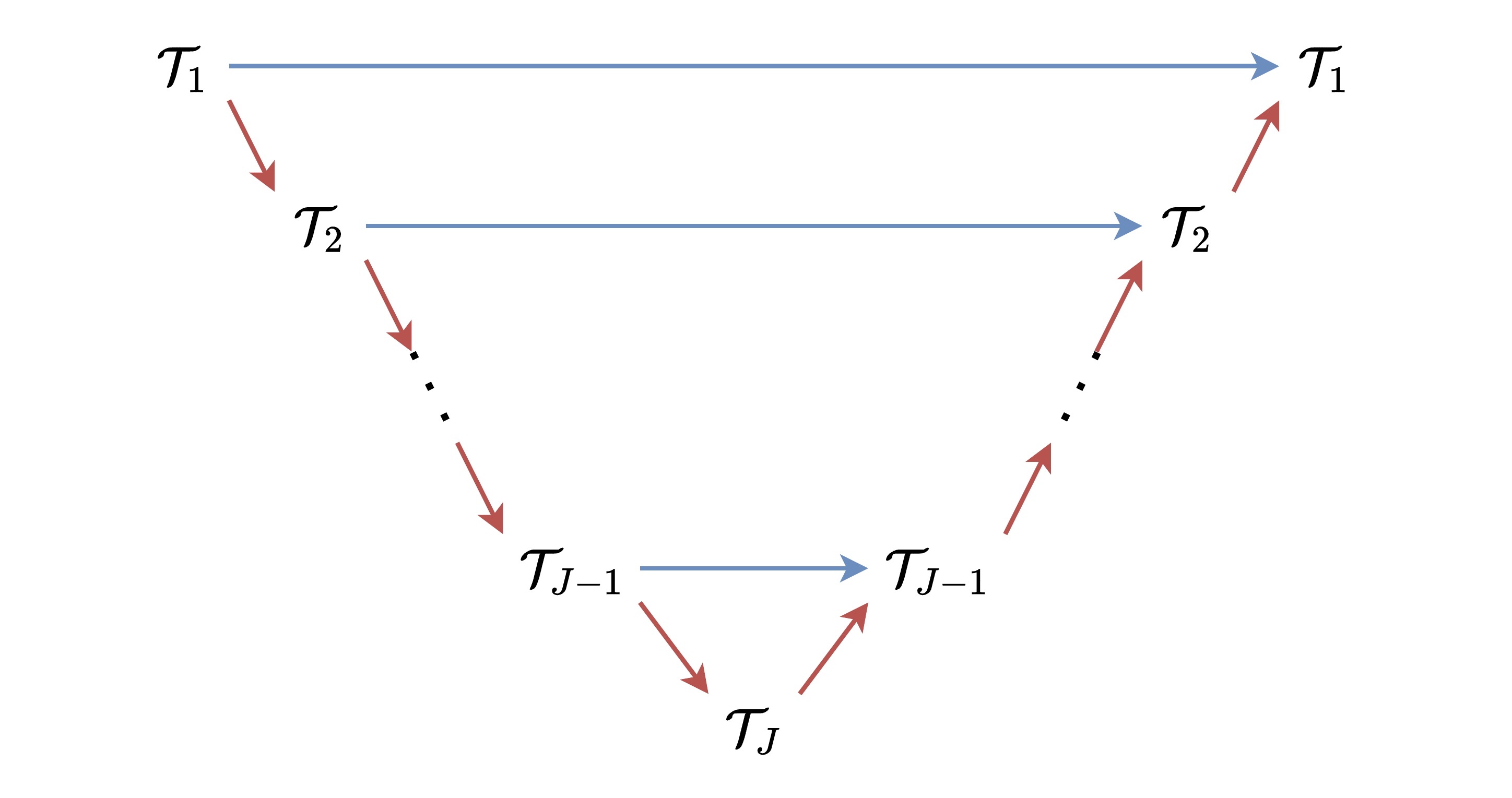}
		\caption{An illustration of a V-cycle in the multigrid method.}
		\label{fig.V}
	\end{figure}

	A \emph{V-cycle} visits the grids in the order
	\begin{align}
		&\underbrace{\mathcal{T}^1\xrightarrow{\mathcal{R}}\mathcal{T}^2\xrightarrow{\mathcal{R}}\cdots\xrightarrow{\mathcal{R}}\mathcal{T}^J}_{\text{coarsening (left) branch}}
		\nonumber\\
		&\xrightarrow{\phantom{XXX}}\underbrace{\mathcal{T}^J\xrightarrow{\mathcal{U}}\cdots\xrightarrow{\mathcal{U}}\mathcal{T}^2\xrightarrow{\mathcal{U}}\mathcal{T}^1}_{\text{refinement (right) branch}},
		\label{eq.mg.cycle}
	\end{align}
	performing computations on each grid before transferring to the next; see Figure~\ref{fig.V}.
	
	As described so far, the V-cycle is purely spatial: it specifies how the scales are traversed, but not what is computed on each. The link to the control problem is made by representing the operators of~\eqref{eq:full_controlled_flow} on this hierarchy. The linear control $W(t)u+d(t)$ is written as a sum of level-wise components, each grid $\mathcal{T}^j$ carrying the convolution that acts at that scale (on the $m_j\times n_j$ grid), and likewise for the nonlinear part $G_{\rm nln}$. The linear and constant parts $G_{\rm ln}$, $G_{\rm const}$ of the model gradient are not represented on the hierarchy; they act once per time step, after the upward sweep. Summing the level-wise components recovers the full control operator, so the hierarchy provides a decomposition of the control across scales. Distributing these components along the coarsening and refinement branches of~\eqref{eq.mg.cycle}, and advancing each by the hybrid splitting of Appendix~\ref{sec.splitting}, yields the encoder--decoder algorithm; the precise bookkeeping---indices, substeps, and skip connections---is given in Appendix~\ref{app.decomposition}.
	
	\section{Decomposition of control variables and the encoder--decoder structure}
	\label{app.decomposition}
	
	The prototype construction of Section~\ref{sec.control} discretizes the linear control operator $W(t)u+d(t)$ on a single spatial grid, which produces a plain feed-forward stack of layers. Discretizing it instead on the multigrid V-cycle of Appendix~\ref{app.multigrid}, by which the substeps of the two-step scheme~\eqref{eq.block} are distributed across the grid levels according to the hybrid splitting of Appendix~\ref{sec.splitting}, turns this stack into an encoder--decoder network. This appendix makes that distribution precise and then reads off the resulting encoder--decoder correspondence. The construction has three ingredients: the two-step scheme~\eqref{eq.block} supplies each layer (an explicit affine step followed by an implicit activation), the multigrid V-cycle supplies the coarsening and refinement that become the encoder and decoder, and the hybrid splitting assigns the operators of \eqref{eq.decom.V} to the individual substeps.
	
	\paragraph{Distribution along the V-cycle.}
	
	The three stages of Section~\ref{sec.implementation} are realized as follows. \emph{(i)} The control $W(\xb,t)$, $d(t)$ and the nonlinear part $G_{\rm nln}$ are decomposed across the grid hierarchy of Appendix~\ref{app.multigrid}; $G_{\rm ln}$ and $G_{\rm const}$ are not. \emph{(ii)} The V-cycle traversal \eqref{eq.mg.cycle} splits each of them into a part $(A,b,S)$ on the coarsening (encoder) branch and a part $(\widetilde A,\widetilde b,\widetilde S)$ on the refinement (decoder) branch, as in \eqref{eq.decom.V}. \emph{(iii)} Within each branch the operators are advanced by the hybrid splitting of Appendix~\ref{sec.splitting}, and are therefore indexed by:
	\begin{itemize}
		\item the grid level $j\in\{1,\dots,J\}$;
		\item a sequential-splitting index $l\in\{1,\dots,L_j\}$, counting the number of two-step scheme applications performed on grid $\mathcal{T}^j$ before transferring to the next grid;
		\item a parallel-splitting index $k\in\{1,\dots,c_j\}$, counting the number of parallel branches kept at level $j$ (these will become channels in the resulting network);
		\item an index corresponding to input $s\in\{1,\dots, c_{j,l}\}$, indicating that it is applied to the $s$-th output from the previous substep, where $c_{j,l}$ is the number of parallel inputs feeding the $(j,l)$-th substep.
	\end{itemize}
	Concretely, with the sums running over the ranges listed above, the decomposition is \eqref{eq:full.A1}--\eqref{eq:full.S1} of Section~\ref{sec.implementation}, where $(A,b,S)$ collects the encoder-branch summands, $(\widetilde A,\widetilde b,\widetilde S)$ the decoder-branch summands, and $(A^{*},b^{*},S^{*})$ those applied on the finest grid after the upward sweep. 
	Only $W$, $d$ and $G_{\rm nln}$ are distributed in this way; $G_{\rm ln}$ and $G_{\rm const}$ are not decomposed across the hierarchy, and appear once per time step in the post-cycle affine step \eqref{eq.postcycle}. 
	In addition to the branch substeps, a final two-step scheme~\eqref{eq.block} is applied on the finest grid to the decoder output: an affine step carrying $(A^{*},b^{*})$ together with $G_{\rm ln}$ and $G_{\rm const}$, which is also where the $c_1$ parallel components are recombined into a single function, followed by the activation step $(I_{\rm id}+\Delta t\,S^{*})^{-1}$ and the projection onto $\Sigma$; see~\eqref{eq.full.final}.

	\paragraph{Choice of $S^{j,l}_k$.}
	To make the implicit step in~\eqref{eq.block.solver} tractable, we arrange that each summand $S^{j,l}_k$ (and each $\widetilde S^{j,l}_{k}$) contains a \emph{single} nonsmooth/nonlinear operator from $G_{\rm nln}$. With this convention the resolvent $(I_{\rm id}+\eta_j\Delta t\,S^{j,l}_k)^{-1}$ that appears in a substep on grid $\mathcal{T}^j$---and $(I_{\rm id}+\Delta t\,S^{*})^{-1}$ for the final step.
	
	\paragraph{From the decomposition to an encoder--decoder.}
	With the distribution \eqref{eq:full.A1}--\eqref{eq:full.S1} fixed, the structural identification stated in Section~\ref{sec.implementation} follows immediately by matching each algorithmic ingredient to a network component:
	\begin{itemize}
		\item Each two-step scheme~\eqref{eq.block} is a linear layer (the explicit step) followed by a model-derived nonlinear activation (the implicit/proximal step).
		\item On the left branch~\eqref{eq.mg.cycle}, such substeps are applied at decreasing spatial resolution (grids $\mathcal{T}^1,\dots,\mathcal{T}^J$) and connected by downsamplings $\mathcal{R}$. The resulting subnetwork is an \emph{encoder}: it produces a sequence of progressively coarser representations of the input.
		\item On the right branch, the same substeps are applied at increasing spatial resolution and connected by upsamplings $\mathcal{U}$, giving a \emph{decoder}.
		\item At each level $j$, the correction step~\eqref{eq.full.cgc} adds the left-branch state $v^{j,L_j}_k$ with the corresponding right-branch state $u^{j,L_j}_k$. This injection of left-branch information into the decoder is precisely a \emph{skip connection}.
		\item The parallel-splitting index $k\in\{1,\dots,c_j\}$ becomes the channel dimension at level $j$.
		\item The control variables $W,d$ together with the parameters $\theta$ of $\Pi_\theta$ provide the learnable weights of the network.
	\end{itemize}
	The correspondence is summarized in Table~\ref{tab.identification}.
	
	\begin{table*}[t]
		\centering
		\caption{The structural identification between Algorithm~\ref{alg.split} and an encoder--decoder neural network.}
		\begin{tabular}{l@{\quad$\longleftrightarrow$\quad}l}
			\hline
			\textbf{Algorithmic ingredient} & \textbf{Network component}\\\hline
			two-step scheme \eqref{eq.block} & linear layer + activation\\
			left branch of V-cycle (with $\mathcal{R}$) & encoder\\
			right branch of V-cycle (with $\mathcal{U}$) & decoder\\
			coarse-grid correction \eqref{eq.full.cgc} & skip connection\\
			parallel-splitting index $k$ at level $j$ & channel dimension\\
			control variables $W,d$ and $\Pi_\theta$ & learnable weights\\
			\hline
		\end{tabular}
		
		\label{tab.identification}
	\end{table*}
	
	In particular, the encoder--decoder topology is \emph{not} an architectural assumption: it is what one obtains by running a hybrid operator-splitting scheme on a multigrid V-cycle. Different choices for either ingredient, such as a different splitting (purely sequential, purely parallel, or a different hybrid pattern) or a different multigrid traversal (W-cycle, F-cycle, etc.), would yield correspondingly different network topologies from the same continuous problem~\eqref{eq:full_controlled_flow}.

	\section{Hyperparameters}
	\label{sec.hyper}
	Following the notation of~\cite[Algorithm~4.2]{tai2024pottsmgnet}, the remaining implementation details are as follows. Some notations are defined in Appendix~\ref{app.decomposition}.
	
	\begin{itemize}
		\item \textbf{Initial condition $H(\cdot)$.} We set $u_0=H(f)$ as a convolution layer followed by batch normalization and the regularizer-induced activation:
		\begin{align}
			H(f)=\chi_R^{\Delta t}(B*f),
		\end{align}
		where $R$ is the selected regularizer and $B$ is a learnable convolution kernel.
		
		\item \textbf{Choice of $d$.} To exploit the multiscale structure of the input image $f$, we make $b^{j,1}_k$ at the first sequential substep of each grid level a function of $f$, and a constant elsewhere:
		\begin{align*}
			&b_k^{j,l}=\begin{cases}
				B_k^{j,l}*f & \mbox{if } l=1,\\
				\beta_{k}^{j,l} & \mbox{otherwise},
			\end{cases} \\
			&\widetilde{b}_k^{j,l}=\begin{cases}
				\widetilde{B}_k^{j,l}*f & \mbox{if } l=1,\\
				\widetilde{\beta}_{k}^{j,l} & \mbox{otherwise},
			\end{cases}
		\end{align*}
		where $B_k^{j,l},\widetilde{B}_k^{j,l}$ are convolution kernels and $\beta_{k}^{j,l},\widetilde{\beta}_k^{j,l}$ are scalar biases, all learned from data.
		
		\item \textbf{Decomposition strategy for $S(u)$ and $\widetilde{S}(u)$.} We set
		\begin{align}
			S_k^{j,l}(u)=\widetilde{S}_k^{j,l}(u)=\partial_v I_{\Sigma}(u)
		\end{align}
		for all substeps except the last one, and $S^*(u)=\partial_v R(u)$ for the last substep.
		The rationale is twofold: (i) evaluating the resolvent of $\partial_v R$ is more expensive than that of $\partial_v I_{\Sigma}$, so assigning most substeps to $\partial_v I_{\Sigma}$ improves efficiency; (ii) using $\partial_v R$ in the final substep ensures that the regularizer $R$ is enforced on the output of each algorithmic iteration.
		
		\item \textbf{Downsampling and upsampling.} Algorithm~\ref{alg.split} requires transferring intermediate solutions between grid levels. We use the standard multigrid transfer operators of Appendix~\ref{app.multigrid}: the restriction $\mathcal{R}$ replaces each $2\times2$ block of the fine grid by its average, and the prolongation $\mathcal{U}$ assigns the value of a coarse pixel to the four corresponding fine pixels. Both are fixed and carry no learnable parameters, since $\mathcal{R}$ and $\mathcal{U}$ transfer between grids and are not part of the control $W$; only the operators $A^{j,l}_{k,s}$, $b^{j,l}_k$ are learned.
		
		\item \textbf{Batch normalization.} To improve training stability, a batch normalization step is inserted before each activation step, except for the final substep. Its learnable shift also plays the role of the scalar bias $\beta_k^{j,l}$ of the substeps with $l>1$, so those are not carried as separate parameters.
		
		\item \textbf{Skip connections.} We replace the fixed weight $\omega_j=1$ in~\eqref{eq.full.cgc} with a learnable weight per level, allowing the network to adjust the size of the coarse-grid correction. The identity map of Appendix~\ref{app.decomposition} is preserved for every value of these weights. Note also $\widetilde c_{j,1}=c_j$: the first decoder substep of level $j$ takes the corrected fine state, so it has $c_j$ parallel inputs rather than $c_{j+1}$.
		
		\item \textbf{Network hyperparameters.} Unless stated otherwise, we use five grid levels ($J=5$), with
		\begin{align*}
			&\{L_1,L_2,L_3,L_4,L_5\}=\{2,2,3,5,5\}, \\
			&\{c_1,c_2,c_3,c_4,c_5\}=\{64,128,256,256,512\}.
		\end{align*}
		We set $\Delta t=1$ and use two time steps. 
		
		\item \textbf{Hyperparameters for $R(u)$.}
		\begin{itemize}
			\item For all three regularizers~\eqref{eq.tv}, \eqref{eq.nltv}, and~\eqref{eq.ct}, the weight $\lambda$ is chosen using Morozov's discrepancy principle \cite{morozov1966solution}. The frequency weight $\kappa$ in~\eqref{eq.ct} is treated as a positive learnable parameter. Positivity is enforced by the reparameterization $\kappa=\mathrm{softplus}(\kappa_{\rm raw})$ with $\kappa_{\rm raw}$ unconstrained and learnable, so that $\kappa>0$ holds throughout training without projection or clipping (which would give a vanishing gradient at the boundary).

			\item For the cosine-transform regularizer, all transforms use the orthonormal DCT (Section~\ref{sec.dct}). 
			\item For TV, the primal--dual solver~\eqref{eq.primaldual} uses equal step sizes $\tau_1=\tau_2=0.35$. 
			In the operator-splitting solver~\eqref{eq.sub.tv.p.update} we set $\tau=0.1$.
			\item For nonlocal TV, the nonlocal weight function $\kappa$ in~\eqref{eq.sub.nltv.kappa} is smoothed with a Gaussian kernel of standard deviation $1$, with bandwidth $h=0.1$ and patch size $3$. We set $\tau=0.25$ in~\eqref{eq.J.nltv.proj}.
			\item Iteration counts of the activation subroutines of Section~\ref{sec.library}. The cosine-transform activation is available in closed form, as the shrinkage \eqref{eq.sub.ct.sol}, and is evaluated exactly with no inner iteration. The TV and nonlocal TV activation is run for $50$ iterations. 
			\item Patch of cosine-transform. In our experiments, using non-overlapping patches creates severe artifacts. We use overlapping patches instead, with an overlapping size ${\rm floor}({\rm pathsize}/4)$.
		\end{itemize}
	\end{itemize}

	\bibliographystyle{abbrv}
	\bibliography{ref}

@article{luo2025neurtv,
  title   = {NeurTV: Total Variation on the Neural Domain},
  author  = {Luo, Yisi and Zhao, Xile and Ye, Kai and Meng, Deyu},
  journal = {SIAM Journal on Imaging Sciences},
  volume  = {18},
  number  = {2},
  year    = {2025}
}

@article{tai2024pottsmgnet,
	title={PottsMGNet: A mathematical explanation of encoder-decoder based neural networks},
	author={Tai, Xue-Cheng and Liu, Hao and Chan, Raymond},
	journal={SIAM Journal on Imaging Sciences},
	volume={17},
	number={1},
	pages={540--594},
	year={2024},
	publisher={SIAM}
}

@article{gurrola2021residual,
	title={A residual dense u-net neural network for image denoising},
	author={Gurrola-Ramos, Javier and Dalmau, Oscar and Alarc{\'o}n, Teresa E},
	journal={IEEE Access},
	volume={9},
	pages={31742--31754},
	year={2021},
	publisher={IEEE}
}

@article{zhang2017beyond,
	title={Beyond a gaussian denoiser: Residual learning of deep cnn for image denoising},
	author={Zhang, Kai and Zuo, Wangmeng and Chen, Yunjin and Meng, Deyu and Zhang, Lei},
	journal={IEEE transactions on image processing},
	volume={26},
	number={7},
	pages={3142--3155},
	year={2017},
	publisher={IEEE}
}

@article{zhang2021plug,
	title={Plug-and-play image restoration with deep denoiser prior},
	author={Zhang, Kai and Li, Yawei and Zuo, Wangmeng and Zhang, Lei and Van Gool, Luc and Timofte, Radu},
	journal={IEEE Transactions on Pattern Analysis and Machine Intelligence},
	volume={44},
	number={10},
	pages={6360--6376},
	year={2021},
	publisher={IEEE}
}

@article{chambolle2011first,
  title={A first-order primal-dual algorithm for convex problems with applications to imaging},
  author={Chambolle, Antonin and Pock, Thomas},
  journal={Journal of mathematical imaging and vision},
  volume={40},
  number={1},
  pages={120--145},
  year={2011},
  publisher={Springer}
}

@article{deng2019new,
  title={A new operator splitting method for the Euler elastica model for image smoothing},
  author={Deng, Liang-Jian and Glowinski, Roland and Tai, Xue-Cheng},
  journal={SIAM Journal on Imaging Sciences},
  volume={12},
  number={2},
  pages={1190--1230},
  year={2019},
  publisher={SIAM}
}

@article{gilboa2009nonlocal,
  title={Nonlocal operators with applications to image processing},
  author={Gilboa, Guy and Osher, Stanley},
  journal={Multiscale Modeling \& Simulation},
  volume={7},
  number={3},
  pages={1005--1028},
  year={2009},
  publisher={SIAM}
}

@article{paulino2021image,
  title={Image inpainting using patch consensus and DCT priors},
  author={Paulino, Ignacio Ram{\'\i}rez and Hounie, Ignacio},
  journal={Image processing on line},
  volume={11},
  pages={1--17},
  year={2021}
}

@article{chambolle2004algorithm,
  title={An algorithm for total variation minimization and applications},
  author={Chambolle, Antonin},
  journal={Journal of Mathematical imaging and vision},
  volume={20},
  number={1},
  pages={89--97},
  year={2004},
  publisher={Springer}
}

@article{cheng2014global,
  title={Global contrast based salient region detection},
  author={Cheng, Ming-Ming and Mitra, Niloy J and Huang, Xiaolei and Torr, Philip HS and Hu, Shi-Min},
  journal={IEEE transactions on pattern analysis and machine intelligence},
  volume={37},
  number={3},
  pages={569--582},
  year={2014},
  publisher={Ieee}
}

@article{shi2015hierarchical,
  title={Hierarchical image saliency detection on extended CSSD},
  author={Shi, Jianping and Yan, Qiong and Xu, Li and Jia, Jiaya},
  journal={IEEE transactions on pattern analysis and machine intelligence},
  volume={38},
  number={4},
  pages={717--729},
  year={2015},
  publisher={IEEE}
}

@article{xu2024worth,
  title={Worth of prior knowledge for enhancing deep learning},
  author={Xu, Hao and Chen, Yuntian and Zhang, Dongxiao},
  journal={Nexus},
  volume={1},
  number={1},
  year={2024},
  publisher={Elsevier}
}

@inproceedings{chen2018neural,
 author = {Chen, Ricky T. Q. and Rubanova, Yulia and Bettencourt, Jesse and Duvenaud, David K},
 booktitle = {Advances in Neural Information Processing Systems},
 pages = {},
 publisher = {Curran Associates, Inc.},
 title = {Neural Ordinary Differential Equations},
 volume = {31},
 year = {2018}
}

@article{ma2020machine,
  title={Machine learning from a continuous viewpoint, {I}},
  author={Weinan, E and Ma, Chao and Wu, Lei},
  journal={Science China Mathematics},
  volume={63},
  number={11},
  pages={2233--2266},
  year={2020},
  publisher={Science in China Press}
}

@article{benning2019deep,
  title={Deep learning as optimal control problems: {M}odels and numerical methods},
  author={Benning, Martin and Celledoni, Elena and Ehrhardt, Matthias J and Owren, Brynjulf and Sch{\"o}nlieb, Carola-Bibiane},
  journal={Journal of Computational Dynamics},
  volume={6},
  number={2},
  pages={171--198},
  year={2019},
  publisher={American Institute of Mathematical Sciences (AIMS)}
}

@article{weinan2017proposal,
  title={A proposal on machine learning via dynamical systems},
  author={Weinan, Ee},
  journal={Communications in Mathematics and Statistics},
  volume={5},
  number={1},
  pages={1--11},
  year={2017},
  publisher={Springer Science and Business Media LLC}
}

@article{haber2018stable,
  title={Stable architectures for deep neural networks},
  author={Haber, Eldad and Ruthotto, Lars},
  journal={Inverse problems},
  volume={34},
  number={1},
  pages={014004},
  year={2018},
  publisher={IOP Publishing}
}

@article{ruthotto2020deep,
  title={Deep neural networks motivated by partial differential equations},
  author={Ruthotto, Lars and Haber, Eldad},
  journal={Journal of Mathematical Imaging and Vision},
  volume={62},
  number={3},
  pages={352--364},
  year={2020},
  publisher={Springer}
}

@article{he2019mgnet,
  title={{MgNet}: {A} unified framework of multigrid and convolutional neural network},
  author={He, Juncai and Xu, Jinchao},
  journal={Science China Mathematics},
  volume={62},
  pages={1331--1354},
  year={2019},
  publisher={Springer}
}

@article{yang2018admm,
  title={{ADMM-CSNet}: {A} deep learning approach for image compressive sensing},
  author={Yang, Yan and Sun, Jian and Li, Huibin and Xu, Zongben},
  journal={IEEE Transactions on Pattern Analysis and Machine Intelligence},
  volume={42},
  number={3},
  pages={521--538},
  year={2018},
  publisher={IEEE}
}

@inproceedings{venkatakrishnan2013plug,
  title={Plug-and-play priors for model based reconstruction},
  author={Venkatakrishnan, Singanallur V and Bouman, Charles A and Wohlberg, Brendt},
  booktitle={2013 IEEE global conference on signal and information processing},
  pages={945--948},
  year={2013},
  organization={IEEE}
}

@inproceedings{martin2024pnp,
  title={{PNP-FLOW}: {P}lug-And-Play Image Restoration with Flow Matching},
  author={Martin, S{\'e}gol{\`e}ne and Gagneux, Anne and Hagemann, Paul and Steidl, Gabriele},
  booktitle={International Conference on Learning Representations},
  year={2025}
}

@inproceedings{long2018pde,
  title={{PDE-Net}: Learning pdes from data},
  author={Long, Zichao and Lu, Yiping and Ma, Xianzhong and Dong, Bin},
  booktitle={International Conference on Machine Learning},
  pages={3208--3216},
  year={2018},
  organization={PMLR}
}

@inproceedings{haber2018learning,
  title={Learning across scales---multiscale methods for convolution neural networks},
  author={Haber, Eldad and Ruthotto, Lars and Holtham, Elliot and Jun, Seong-Hwan},
  booktitle={Proceedings of the AAAI conference on artificial intelligence},
  volume={32},
  number={1},
  year={2018}
}

@article{cheng2023continuous,
  title={Continuous u-net: Faster, greater and noiseless},
  author={Cheng, Chun-Wun and Runkel, Christina and Liu, Lihao and Chan, Raymond H and Sch{\"o}nlieb, Carola-Bibiane and Aviles-Rivero, Angelica I},
  journal={arXiv preprint arXiv:2302.00626},
  year={2023}
}

@article{lan2023dosnet,
  title={DOSnet as a non-black-box PDE solver: When deep learning meets operator splitting},
  author={Lan, Yuan and Li, Zhen and Sun, Jie and Xiang, Yang},
  journal={Journal of Computational Physics},
  volume={491},
  pages={112343},
  year={2023},
  publisher={Elsevier}
}

@article{liu2022deep,
  title={Deep convolutional neural networks with spatial regularization, volume and star-shape priors for image segmentation},
  author={Liu, Jun and Wang, Xiangyue and Tai, Xue-Cheng},
  journal={Journal of Mathematical Imaging and Vision},
  volume={64},
  number={6},
  pages={625--645},
  year={2022},
  publisher={Springer}
}

@article{li2026topology,
  title={Topology-Guaranteed Image Segmentation: Enforcing Connectivity, Genus, and Width Constraints},
  author={Li, Wenxiao and Tai, Xue-Cheng and Liu, Jun},
  journal={arXiv preprint arXiv:2601.11409},
  year={2026}
}

@article{zhang2025deep,
  title={Deep convolutional neural networks meet variational shape compactness priors for image segmentation},
  author={Zhang, Kehui and Li, Lingfeng and Liu, Hao and Yuan, Jing and Tai, Xue-Cheng},
  journal={Neurocomputing},
  volume={623},
  pages={129395},
  year={2025},
  publisher={Elsevier}
}

@article{bao2026weak,
  title={Weak adversarial networks for interface optimal design problems under physical constraints},
  author={Bao, Gang and Wang, Dong and Zou, Boyi},
  journal={Inverse Problems and Imaging},
  year={2026},
  publisher={Inverse Problems and Imaging}
}

@article{zang2020weak,
  title={Weak adversarial networks for high-dimensional partial differential equations},
  author={Zang, Yaohua and Bao, Gang and Ye, Xiaojing and Zhou, Haomin},
  journal={Journal of Computational Physics},
  volume={411},
  pages={109409},
  year={2020},
  publisher={Elsevier}
}

@article{tai2024mathematical,
  title={A mathematical explanation of UNet},
  author={Tai, Xue-Cheng and Liu, Hao and Chan, Raymond H and Li, Lingfeng},
  journal={arXiv preprint arXiv:2410.04434},
  year={2024}
}

@article{tai2025mathematical,
  title={A Mathematical Explanation of Transformers for Large Language Models and GPTs},
  author={Tai, Xue-Cheng and Liu, Hao and Li, Lingfeng and Chan, Raymond H},
  journal={arXiv preprint arXiv:2510.03989},
  year={2025}
}

@article{liu2024double,
  title={Double-well net for image segmentation},
  author={Liu, Hao and Liu, Jun and Chan, Raymond H and Tai, Xue-Cheng},
  journal={Multiscale Modeling \& Simulation},
  volume={22},
  number={4},
  pages={1449--1477},
  year={2024},
  publisher={SIAM}
}

@article{guo2026interpolation,
  title={On Interpolation Formulas Describing Neural Network Generalization},
  author={Guo, Jin and He, Roy Y and Morel, Jean-Michel},
  journal={arXiv preprint arXiv:2603.13872},
  year={2026}
}

@article{tai2002global,
  title={Global and uniform convergence of subspace correction methods for some convex optimization problems},
  author={Tai, Xue-Cheng and Xu, Jinchao},
  journal={Mathematics of Computation},
  volume={71},
  number={237},
  pages={105--124},
  year={2002}
}

@article{xu1992iterative,
  title={Iterative methods by space decomposition and subspace correction},
  author={Xu, Jinchao},
  journal={SIAM review},
  volume={34},
  number={4},
  pages={581--613},
  year={1992},
  publisher={SIAM}
}

@inproceedings{graves2013speech,
  title={Speech recognition with deep recurrent neural networks},
  author={Graves, Alex and Mohamed, Abdel-rahman and Hinton, Geoffrey},
  booktitle={2013 IEEE International Conference on Acoustics, Speech and Signal Processing},
  pages={6645--6649},
  year={2013},
  organization={IEEE}
}

@article{lu2021learning,
  title={Learning nonlinear operators via {DeepONet} based on the universal approximation theorem of operators},
  author={Lu, Lu and Jin, Pengzhan and Pang, Guofei and Zhang, Zhongqiang and Karniadakis, George Em},
  journal={Nature Machine Intelligence},
  volume={3},
  number={3},
  pages={218--229},
  year={2021},
  publisher={Nature Publishing Group UK London}
}

@article{krizhevsky2012imagenet,
  title={Imagenet classification with deep convolutional neural networks},
  author={Krizhevsky, Alex and Sutskever, Ilya and Hinton, Geoffrey E},
  journal={Advances in Neural Information Processing Systems},
  volume={25},
  year={2012}
}

@incollection{glowinski2017some,
  title={Some facts about operator-splitting and alternating direction methods},
  author={Glowinski, Roland and Pan, Tsorng-Whay and Tai, Xue-Cheng},
  booktitle={Splitting Methods in Communication, Imaging, Science, and Engineering},
  pages={19--94},
  year={2017},
  publisher={Springer}
}

@article{lu1992parallel,
  title={A parallel splitting-up method for partial differential equations and its applications to Navier-Stokes equations},
  author={Lu, T and Neittaanmaki, P and Tai, X-C},
  journal={ESAIM: Mathematical Modelling and Numerical Analysis},
  volume={26},
  number={6},
  pages={673--708},
  year={1992},
  publisher={EDP Sciences}
}

@article{chan1994domain,
  title={Domain decomposition algorithms},
  author={Chan, Tony F and Mathew, Tarek P},
  journal={Acta numerica},
  volume={3},
  pages={61--143},
  year={1994},
  publisher={Cambridge University Press}
}

@article{chen2026neuralflowoperatorsapproximate,
  title={Neural Flow Operators can Approximate any Operator: Abstract Frameworks and Universal Approximations},
  author={Chen, Shuang and He, Juncai and Tai, Xue-Cheng},
  journal={arXiv preprint arXiv:2605.22557},
  year={2026}
}

@article{huang2026pi,
  title={PI-DOSnet: A Physics-Informed Deep Operator-Splitting Network for Evolution Partial Differential Equations},
  author={Huang, Jizu and Qian, Yue and Zhou, Tao},
  journal={arXiv preprint arXiv:2606.22514},
  year={2026}
}

@article{morozov1966solution,
  title={On the solution of functional equations by the method of regularization},
  author={Morozov, VAJD},
  journal={Doklady Akademii Nauk SSSR},
  volume={167},
  number={3},
  pages={510},
  year={1966}
}
\end{document}